\pdfoutput=1
\documentclass[10pt,twocolumn,letterpaper]{article}
\PassOptionsToPackage{table}{xcolor} %

\usepackage{aa3d}
\usepackage{booktabs}
\usepackage{graphicx}
\usepackage{xcolor}
\usepackage{amssymb}
\usepackage{multirow}
\usepackage{pifont}   %
\usepackage{colortbl} %
\usepackage{placeins} %

\definecolor{qcar}{RGB}{47,109,181}
\definecolor{qveh}{RGB}{123,91,181}
\definecolor{qped}{RGB}{217,72,43}
\definecolor{qtwo}{RGB}{31,158,137}
\definecolor{qsta}{RGB}{227,155,27}
\definecolor{qobj}{RGB}{110,110,110}
\definecolor{qfp}{RGB}{217,50,43}
\definecolor{qmiss}{RGB}{237,140,20}
\definecolor{qhit}{RGB}{120,120,120}
\newcommand{\qbox}[1]{\textcolor{#1}{\rule{1.6ex}{1.6ex}}}
\newcommand{\qlegend}{\footnotesize
  \qbox{qcar}~Car \quad \qbox{qveh}~Truck, bus, trailer, constr.\ vehicle \quad \qbox{qped}~Persons \quad
  \qbox{qtwo}~Two-wheelers \quad \qbox{qsta}~Cone, barrier \quad \qbox{qobj}~Class-agnostic (UNION) \quad
  \fbox{\rule{0pt}{1.1ex}\hspace{1.1ex}}~GT (BEV)}

\definecolor{linkblue}{rgb}{0.21,0.49,0.74}
\usepackage[breaklinks,colorlinks,allcolors=linkblue]{hyperref}
\hypersetup{pdftitle={AnnoAnything3D: Automatically Annotate Anything, Anywhere in 3D},pdfauthor={Lei Wan, Yijie Zhang, Zeyun Zhong, Cris Cyrus, J\"urgen Beyerer, Hannan Ejaz Keen, Alexey Vinel}}

\newcommand{\papertitle}{AnnoAnything3D: Automatically Annotate Anything, Anywhere in 3D}
\title{\papertitle}

\IfFileExists{latexml.sty}{\usepackage{latexml}}{\newif\iflatexml}
\iflatexml
\author{Lei Wan\thanks{Equal contribution.}\\
XITASO GmbH, Germany\\
Karlsruhe Institute of Technology (KIT), Germany\\
\texttt{lei.wan@xitaso.com}
\and
Yijie Zhang\thanks{Equal contribution.}\\
Karlsruhe Institute of Technology (KIT), Germany\\
\texttt{yijie.zhang@student.kit.edu}
\and
Zeyun Zhong\\
Karlsruhe Institute of Technology (KIT), Germany\\
\texttt{zeyun.zhong@kit.edu}
\and
Cris Cyrus\\
Karlsruhe Institute of Technology (KIT), Germany\\
\texttt{cris.cyrus@student.kit.edu}
\and
J{\"u}rgen Beyerer\\
Karlsruhe Institute of Technology (KIT), Germany\\
Fraunhofer IOSB, Germany\\
\texttt{juergen.beyerer@iosb.fraunhofer.de}
\and
Hannan Ejaz Keen\\
XITASO GmbH, Germany\\
\texttt{hannan.keen@xitaso.com}
\and
Alexey Vinel\\
Karlsruhe Institute of Technology (KIT), Germany\\
\texttt{alexey.vinel@kit.edu}}
\else
\author{Lei Wan$^{1,2\ast}$ \and Yijie Zhang$^{2\ast}$ \and Zeyun Zhong$^{2}$ \and Cris Cyrus$^{2}$ \and J{\"u}rgen Beyerer$^{2,3}$ \and Hannan Ejaz Keen$^{1}$ \and Alexey Vinel$^{2}$}
\fi
\date{}

\begin{document}
\twocolumn[{%
\renewcommand\twocolumn[1][]{#1}%
\maketitle
\iflatexml\else
\vspace*{-2.4em}
\begin{center}
  $^{1}$XITASO GmbH, Germany\quad $^{2}$Karlsruhe Institute of Technology (KIT), Germany\quad $^{3}$Fraunhofer IOSB, Germany\\[0.4em]
  {\small\texttt{\{lei.wan,\,hannan.keen\}@xitaso.com}\quad \texttt{\{zeyun.zhong,\,alexey.vinel\}@kit.edu}}\\
  {\small\texttt{\{yijie.zhang,\,cris.cyrus\}@student.kit.edu}\quad \texttt{juergen.beyerer@iosb.fraunhofer.de}}
\end{center}
\fi
\begin{center}
    \centering
    \captionsetup{type=figure}
    \includegraphics[width=\textwidth]{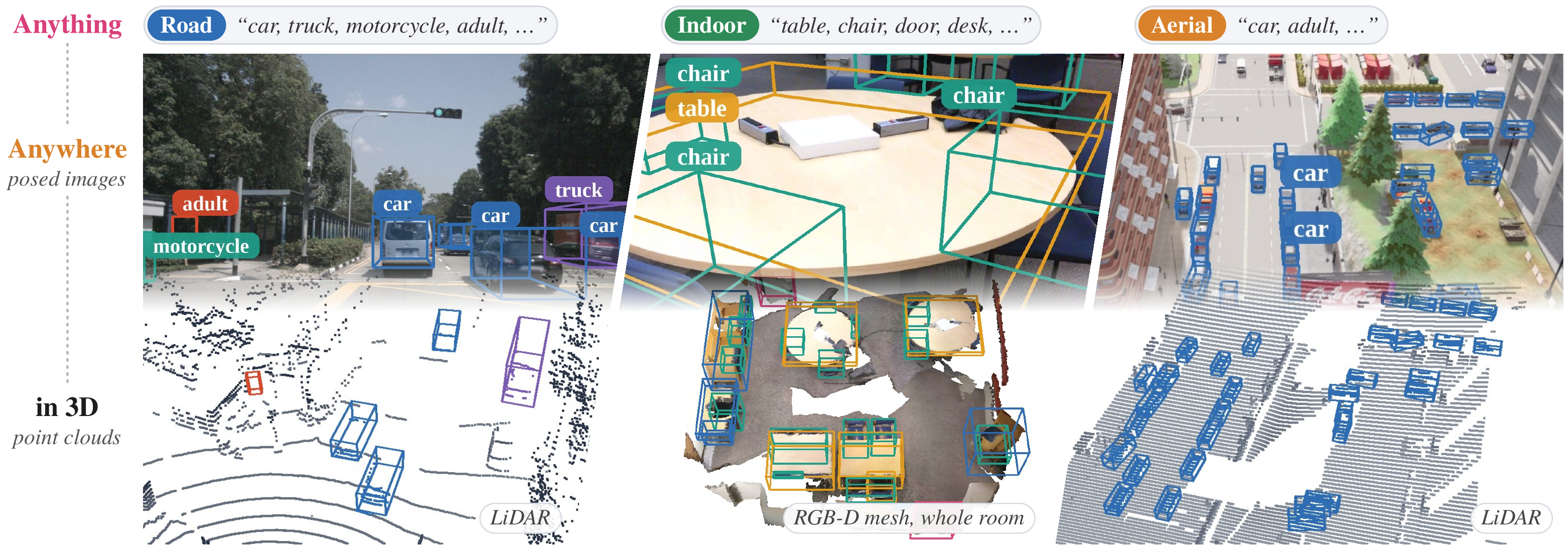}
    \caption{\textbf{Zero-shot 3D annotation of anything, anywhere.} Given only category names, AnnoAnything3D produces 3D boxes on the road, indoors, and in the air. All boxes shown are obtained without any 3D box labels.}
    \label{fig:teaser}
\end{center}%
}]
\iflatexml\else
{\renewcommand{\thefootnote}{\fnsymbol{footnote}}\footnotetext[1]{Equal contribution.}}
\fi
\begin{abstract}

3D object detectors depend on human-annotated 3D boxes, which are costly to extend to new categories and domains. A natural alternative is to generate these annotations with 2D foundation models, which recognize objects beyond fixed vocabularies.
However, their predictions are not reliable labels. Semantic errors, such as background false positives and fine-grained confusions, pass into the 3D boxes and into any model trained on them. Lifting into 3D adds geometric noise: background points fall inside object masks, and per-frame boxes jitter over time. Moreover, the sparse points of a partially visible object do not determine its orientation.
We present AnnoAnything3D, a framework that addresses each failure at its source. A selective vision-language model (VLM) verifier retains, relabels, or rejects the low-confidence candidates before they are lifted to 3D and keeps the high-confidence ones. Geometry-aware 3D recovery removes background points by density clustering and adds static points from neighboring frames, and trajectory refinement fuses and smooths the boxes of each object over time. Because appearance reveals heading even when the points cover only one surface, a visually predicted yaw serves as a prior for fitting the box orientation to the denoised points.
With the same frozen models and settings, we evaluate AnnoAnything3D on Waymo, nuScenes, ScanNet20, and a synthetic UAV dataset collected in CARLA-Air, which cover driving, indoor, and aerial scenes. Without any 3D annotation, it reaches 51.0 mAP$_{25}$ on ScanNet, 14.7 points higher than the zero-shot Zoo3D. With each method at its best score threshold, it roughly doubles the vehicle AP$_{3D}$ of the strongest baseline on Waymo and the UAV dataset (32.0 \vs 15.0 and 59.2 \vs 30.6) and exceeds AutoExpert by 3.7 mAP$_{3D}$ on nuScenes. Code and models will be released.
\end{abstract}
    
\section{Introduction}
\label{sec:intro}

3D object detection provides the semantic and spatial understanding required by autonomous driving, indoor robotics, and aerial perception. Fully supervised methods~\cite{votenet,yin2021centerpoint,voxelrcnn,bai2022transfusion} have achieved substantial progress through human-annotated 3D bounding boxes, but extending this supervision across categories and domains remains costly. Self-supervised approaches~\cite{pointcontrast,modest,oyster,cpd,liso} exploit learning signals derived from observations or automatically generated targets, while semi-supervised methods~\cite{sess,3dioumatch,detmatch} combine labeled and unlabeled data to reduce annotation requirements. More recently, foundation models have enabled zero-shot transfer of broad visual knowledge, opening a path toward recognizing objects beyond task-specific training vocabularies. These advances motivate a central question: \emph{how can zero-shot 2D predictions become reliable 3D labels for any category in any domain, without any 3D annotation?}

\begin{figure}[t]
    \centering
    \includegraphics[width=\linewidth]{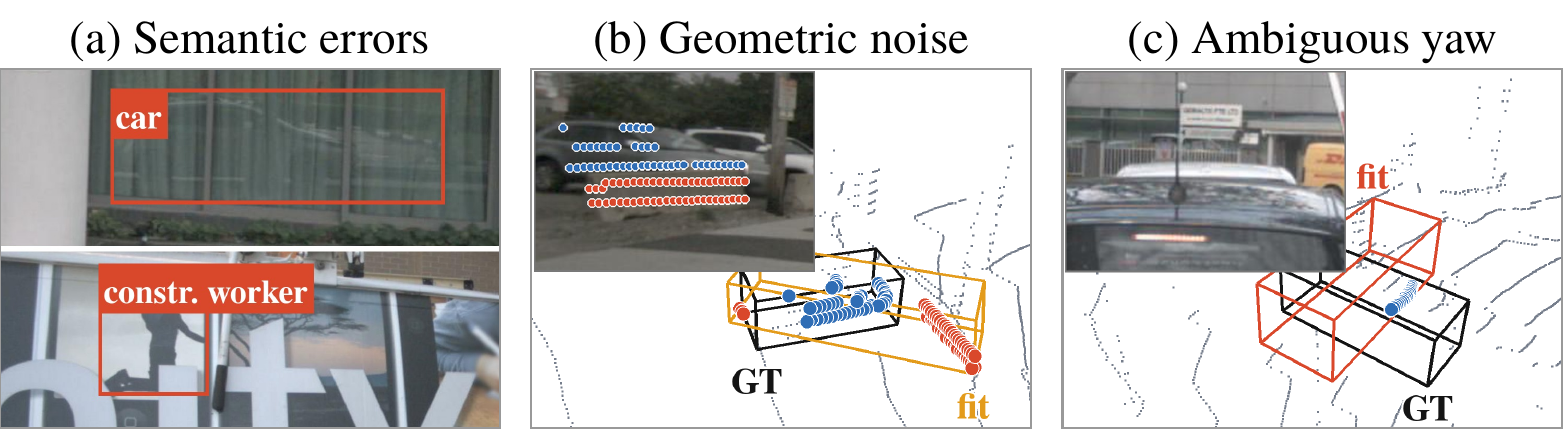}
    \caption{Failures of zero-shot 2D predictions as 3D labels (nuScenes). (a)~Detections of a car reflected in glass and of a person on a billboard (\cref{sec:method_vlm}). (b)~LiDAR points in the mask of a car, blue inside and red outside the ground-truth box (GT); the red ones lie on a curb in front of the car. Fitted to all of them, the box (orange) stretches to the curb (\cref{sec:method_geometry}). (c)~A car seen only from the rear: its points (blue) cover one face, and without the orientation prior the fitted box (red) swaps length and width (\cref{sec:method_fitting}).}
    \label{fig:failures}
\end{figure}

A key challenge is that zero-shot 2D predictions are not reliable 3D labels, and they fail in three ways (\cref{fig:failures}). First, semantic errors, such as background false positives, fine-grained confusions, and objects that are only images, such as a car reflected in a window or a person on a billboard, pass into the 3D boxes and into any model trained on them. Second, lifting into 3D adds geometric noise: background points fall inside the object mask, and per-frame boxes jitter over time. Third, the sparse points of a partially visible object may reveal the orientation of an observed surface rather than that of the complete object. Addressing these failures requires controlling which predictions become supervision, removing the points that do not belong to the object, and using evidence beyond the visible points.

We introduce AnnoAnything3D, a unified framework that meets these requirements (\cref{fig:teaser}). A selective vision-language model (VLM) verifier inspects region-marked crops of the low-confidence candidates and retains, relabels, or rejects each of them, while the high-confidence candidates are kept. Geometry-aware 3D recovery then removes background points from each instance by density clustering and adds static points from neighboring frames, and trajectory refinement fuses and smooths the boxes of each object over time. For 3D box generation, we use image appearance as evidence beyond the visible points: the visually predicted yaw serves as a prior, and geometric fitting over denoised instance points selects among local orientation hypotheses around it.

We evaluate on Waymo~\cite{sun2020waymo}, nuScenes~\cite{caesar2020nuscenes}, ScanNet20~\cite{scannet}, and a synthetic UAV dataset that we collect in CARLA-Air~\cite{carlaair}, which cover driving, indoor, and aerial scenes, with the same frozen models and settings on all four. Without 3D annotation, AnnoAnything3D exceeds the zero-shot Zoo3D~\cite{lemeshko2025zoo3d} by 14.7 mAP$_{25}$ on ScanNet. At the best score threshold of each method, it roughly doubles the vehicle AP$_{3D}$ of the strongest baseline on Waymo and the UAV dataset and exceeds AutoExpert~\cite{ma2025annoguide} by 3.7 mAP$_{3D}$ on nuScenes. Our contributions are:
\begin{itemize}
  \item A zero-shot framework that turns category names into 3D boxes in driving, indoor, and aerial scenes with the same models and settings, using LiDAR or points reconstructed from images. It recognizes in 2D and only fits geometry in 3D, so no learned 3D feature ties it to a sensor.
  \item Selective VLM verification after detection: the VLM decides only the category of low-confidence candidates, which removes semantic errors per instance without guideline images or target-domain labels.
  \item Visual-orientation-guided box fitting: an orientation estimator gives a continuous yaw prior, which the points refine in a narrow window. With the same boxes and fitting, it lowers the median yaw error of a four-view VLM prior from 17.6 to 2.5$^{\circ}$ (\cref{tab:yaw_prior}).
\end{itemize}

\section{Related Work}
\label{sec:related}

\iflatexml\else\begin{figure*}[t]
    \centering
    \includegraphics[width=\textwidth]{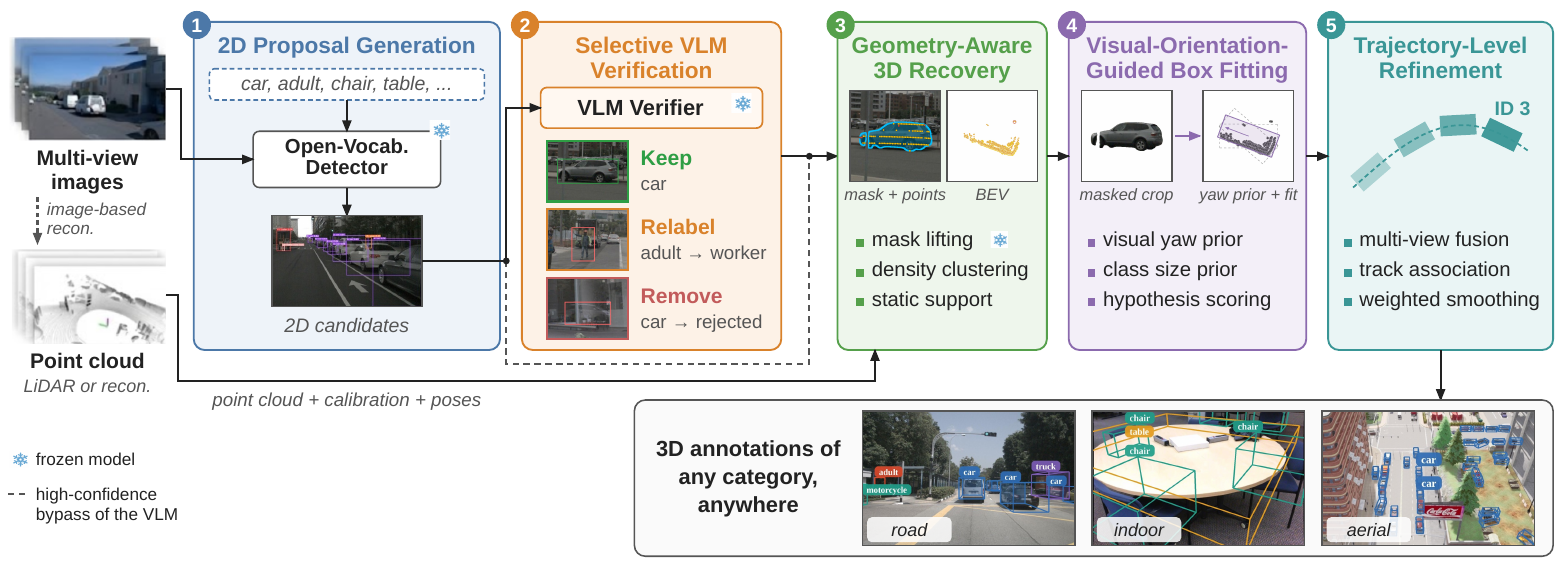}
    \caption{Overview of AnnoAnything3D. A frozen open-vocabulary detector proposes 2D candidates for the given category names, and a frozen VLM keeps, relabels, or removes the uncertain ones, whose confidence score $s$ is below a threshold $\tau_{\text{v}}$. The accepted and verified candidates form the 2D pseudo-labels, which are lifted into 3D by geometry-aware 3D recovery, fitted with a visual orientation prior, and refined into trajectories. The point cloud comes from LiDAR or from a reconstruction of the images. High-confidence candidates bypass the VLM (dashed). Snowflake: frozen model.}
    \label{fig:pipeline}
\end{figure*}
\fi

\paragraph{Open-Vocabulary Detection with Foundation Models.}
Vision-language pretraining~\cite{radford2021clip} has made open-vocabulary recognition practical: current detectors localize arbitrary categories from text prompts~\cite{minderer2022simple,minderer2023scaling,li2022glip,liu2023groundingdino,zhou2022detic}, and promptable segmenters produce object-aligned masks~\cite{kirillov2023sam}. Extensions to 3D follow two routes, distilling vision-language features into point clouds~\cite{peng2023openscene} or lifting 2D detections into 3D boxes~\cite{etchegaray2024find,zhang2024opensight}\cite{ov3det}. Both routes take the semantics of the 2D model as given and evaluate recognition at inference time, where an error affects only one output. When predictions become training labels, however, a mislabeled region is learned and repeated. We therefore use these models only as a high-recall proposal source and verify their low-confidence predictions before they become supervision.

\paragraph{Label-Efficient and Cross-Domain 3D Detection.}
Label-efficient 3D detectors learn from pseudo-labels, obtained from point-cloud cues such as motion, temporal persistence, or shape priors in unsupervised methods~\cite{modest,oyster,liso,cpd}, from sequence aggregation in offboard methods~\cite{qi2021offboard}, or from a teacher model in semi-supervised~\cite{liu2021unbiased} and cross-domain self-training~\cite{st3d}. These methods share two design choices. First, they control pseudo-label quality with confidence scores or geometric consistency, which cannot detect a well-localized object with the wrong category. Second, they adapt a 3D detector, whose learned features depend on the sensor and point density of each domain. We make the opposite choice in both cases: a VLM checks semantics on image evidence, and adaptation takes place in a 2D detector, so that the 3D stage reduces to geometric fitting shared across domains.

\paragraph{3D Auto-Annotation}
Recent auto-annotation methods generate 3D boxes without manual 3D labels and differ mainly in where semantics and geometry come from. LiDAR-centric methods find objects through clustering and scene flow and assign classes through appearance clustering or distilled 2D knowledge~\cite{lentsch2025union,sun2025annofreeod}. Foundation-model-based methods take categories from 2D detectors or masks and recover boxes by aligning them with points, using class size statistics, multi-view mask clustering, or tracked pseudo-LiDAR shapes~\cite{zhou2023openannotate3d,lee2025openbox,lemeshko2025zoo3d,lee2025plot}. These annotators accept the semantics of their 2D source without per-instance verification, and most are built for a single domain. Closest to our work, AutoExpert~\cite{ma2025annoguide} adapts the 2D detector to expert guidelines by prompt search and few-shot fine-tuning on the guideline images. It then asks a VLM for the size and one of four views (front, rear, left, right) of each detection, which initializes a search over the box position and yaw. AnnoAnything3D asks the two foundation models different questions. The VLM checks only the category of uncertain candidates after detection, so semantic errors are corrected per instance from category names alone. The yaw prior comes from an orientation estimator that predicts a continuous azimuth. A four-way view label leaves errors of up to $45^{\circ}$, which a narrow search cannot remove when the points cover only one face of the object (\cref{tab:yaw_prior}).

\section{Method}
\label{sec:method}

\subsection{Problem Formulation}
\label{sec:method_setup}

Our goal is to annotate the objects of a given set of categories $\mathcal{C}$ in a scene with 3D bounding boxes.
Each category is specified only by its name.
Box fitting also uses a size prior $(L, W, H)$, \ie, a typical length, width, and height, for each category, which we set by hand (\cref{tab:supp_priors} in \cref{sec:supp_recovery}).

The input consists of posed images, \ie, images with known camera intrinsics and extrinsics, and a point cloud $P$ of the same scene.
The point cloud can be captured by a LiDAR or a depth sensor, or, when only images are available, reconstructed from the posed images~\cite{dust3r,dvgt}.
We make no assumption about the sensor that produces $P$; we only require that $P$ is metric, gravity-aligned, and registered to the images, so that every point projects into every image.

For each object, the output is a category label $c \in \mathcal{C}$ and a gravity-aligned 3D box $\mathbf{b} = (x, y, z, l, w, h, \theta)$, parameterized by its center $(x, y, z)$, its length, width, and height $(l, w, h)$, and its yaw angle $\theta$ about the vertical axis.
For sequential input, each box additionally carries a track ID $u$, which is shared by all boxes of the same object across frames and thus establishes their temporal correspondence.

\subsection{Overview}
\label{sec:method_overview}
\iflatexml\begin{figure*}[t]
    \centering
    \includegraphics[width=\textwidth]{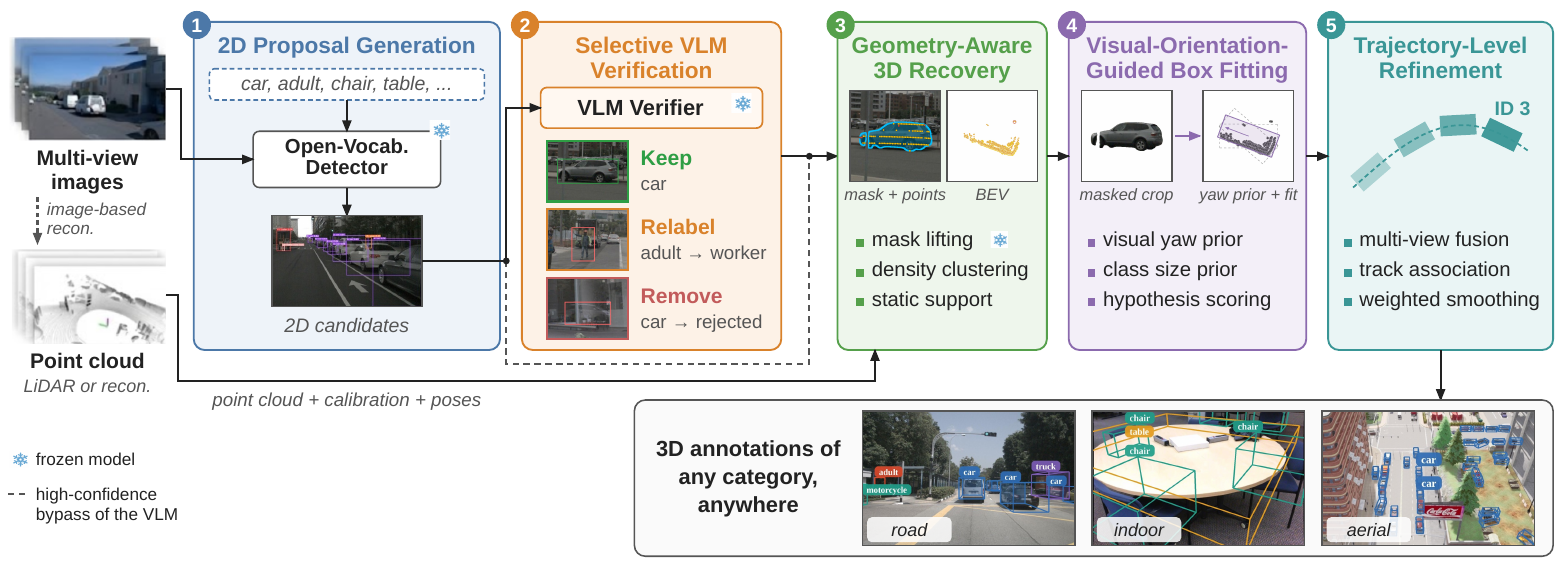}
    \caption{Overview of AnnoAnything3D. A frozen open-vocabulary detector proposes 2D candidates for the given category names, and a frozen VLM keeps, relabels, or removes the uncertain ones, whose confidence score $s$ is below a threshold $\tau_{\text{v}}$. The accepted and verified candidates form the 2D pseudo-labels, which are lifted into 3D by geometry-aware 3D recovery, fitted with a visual orientation prior, and refined into trajectories. The point cloud comes from LiDAR or from a reconstruction of the images. High-confidence candidates bypass the VLM (dashed). Snowflake: frozen model.}
    \label{fig:pipeline}
\end{figure*}
\fi

\cref{fig:pipeline} illustrates the pipeline.
Its central idea is to solve recognition in 2D, where open-vocabulary models are strong, and to use the point cloud only to localize the recognized objects in 3D.
A frozen open-vocabulary detector proposes 2D candidates for the categories in $\mathcal{C}$, and a frozen VLM keeps, relabels, or removes the uncertain ones (\cref{sec:method_vlm}).
Geometry-aware 3D recovery lifts each 2D pseudo-label to the 3D points of its instance (\cref{sec:method_geometry}), a box is fitted to these points with a yaw prior predicted from the image (\cref{sec:method_fitting}), and trajectory refinement makes the boxes of each object consistent over time (\cref{sec:method_temporal}).
All models are frozen, so the pipeline runs zero-shot.
Optionally, when 2D box annotations of base categories are available, the pseudo-labels fine-tune a 2D detector that recovers small, distant, and occluded objects (\cref{sec:method_self_evolution}).

\subsection{Selective   VLM Verification}
\label{sec:method_vlm}

Each candidate produced by the detectors is a triplet $(B, c, s)$, consisting of a 2D box $B$, a label $c \in \mathcal{C}$, and a confidence score $s$.
Open-vocabulary detectors produce two types of errors that the confidence score does not reliably expose: false positives on object-like background, such as people on billboards, reflections, and shadows, and confusions between fine-grained categories, such as \textit{adult} and \textit{construction worker}.
Since both types of error concern what a box contains rather than where it lies, we correct them with a frozen VLM.
We deliberately use the VLM as a verifier rather than as a detector: localization remains the task of the detectors, at which they outperform VLMs (\cref{tab:vlm_comparison} in \cref{sec:supp_ablation}), and the VLM only answers a region-level recognition question about a candidate.
Querying the VLM is, however, far more expensive than running a detector, and most confident candidates are already correct.
We therefore verify only the uncertain candidates, \ie, those whose confidence score $s$ is below a verification threshold $\tau_{\text{v}}$, and accept the remaining candidates unchanged.

\begin{figure}[t]
    \centering
    \includegraphics[width=\linewidth]{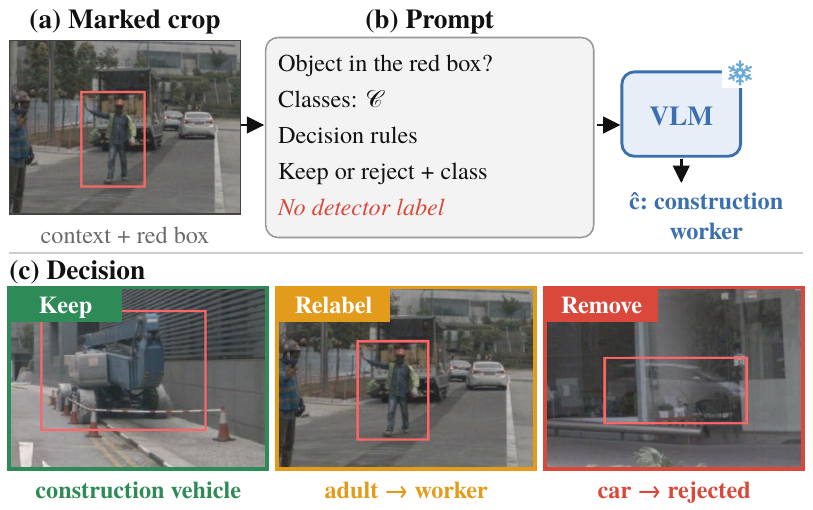}
    \caption{Selective VLM verification of a candidate with $s < \tau_{\text{v}}$. (a) The image is cropped around the candidate with a context margin, and the candidate box is marked in red. (b) The prompt contains the task, the taxonomy, and decision rules. (c) The VLM rejects the candidate or predicts a category $\hat{c}$, which keeps, relabels, or removes the candidate; examples from nuScenes.}
    \label{fig:vlm}
\end{figure}

\cref{fig:vlm} illustrates the verification of a single candidate.
We first crop the image around $B$ and enlarge the crop by a context margin.
The margin is adapted to the candidate: it is larger for small or truncated boxes, whose category is often ambiguous without the surrounding scene.
Following visual prompting with red markers~\cite{redcircle}, we draw $B$ as a red rectangle within the crop, which directs the VLM to the candidate object while preserving the context needed to recognize it.

The marked crop is then combined with a text prompt.
The prompt defines the task as identifying the primary object inside the red rectangle and lists the taxonomy $\mathcal{C}$.
It further specifies decision rules for frequent confusions: canonicalization rules map common names to categories in $\mathcal{C}$ (\eg, \textit{SUV} to \textit{car}), and hard constraints set the evidence needed for fine-grained categories (\eg, a pedestrian is labeled \textit{adult} unless cues of a child or an occupation are clear).
\cref{fig:supp_prompt} in \cref{sec:supp_ablation} gives the full prompt.
Importantly, the prompt does not reveal the detector label $c$.
Without the label, the VLM must recognize the object from visual evidence alone instead of judging a given answer.
In our prompt study (\cref{tab:vlm_prompt_design} in \cref{sec:supp_ablation}), hiding the label together with adding decision rules gives better verification than prompts with the label.

Finally, the VLM answers whether the box contains a target object and gives a category $\hat{c} \in \mathcal{C}$.
The candidate is removed if the VLM rejects it, relabeled to $\hat{c}$ if $\hat{c} \neq c$, and kept otherwise.
The accepted and verified candidates together form the 2D pseudo-labels, which are lifted into 3D (\cref{sec:method_geometry}).

\subsection{Visual-Orientation-Guided 3D Box Fitting}
\label{sec:method_fitting}

\begin{figure}[t]
    \centering
    \includegraphics[width=\linewidth]{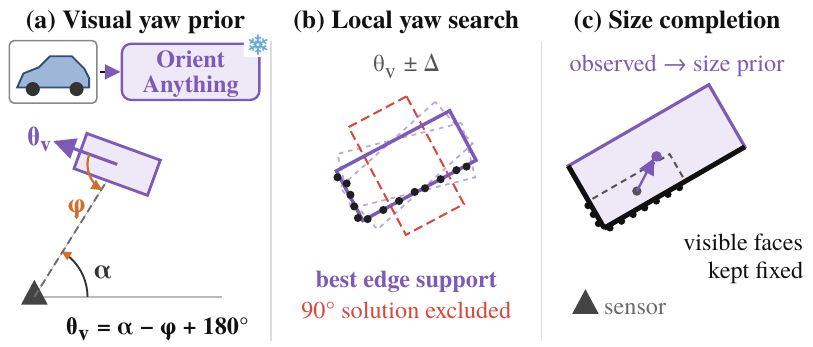}
    \caption{Visual-orientation-guided box fitting in bird's-eye view (BEV). (a) An orientation estimator predicts the azimuth $\phi$ of the object relative to the viewing ray from the masked crop; with the direction $\alpha$ of the ray, it gives the yaw prior $\theta_{\text{v}}$. (b) Yaw hypotheses within $\theta_{\text{v}} \pm \Delta$, a window of half-width $\Delta$, are scored by the edge support of the points, which excludes the $90^{\circ}$ solution. (c) The box is completed to the category size prior while its visible faces are kept fixed.}
    \label{fig:fitting}
\end{figure}

Given the instance points $P_o$ of an object $o$ (\cref{sec:method_geometry}), we fit a gravity-aligned box $\mathbf{b}$.
The yaw $\theta$ is the hardest parameter: the sparse points cover only the one or two sides facing the sensor and rarely show whether a visible side is the front, the back, or a lateral side.
Confusing them rotates the box by $90^{\circ}$ or $180^{\circ}$, so a search over all yaws often fails, whereas the image shows cues such as the windshield and the lights that identify the visible side.
We therefore take a coarse yaw prior from the image and let the points determine the precise yaw, position, and size (\cref{fig:fitting}).

To obtain the prior, we crop the image around the 2D box with a context margin and fill the pixels outside the instance mask with white, so that the estimator sees only the object.
A frozen orientation estimator, Orient Anything V2~\cite{orientanythingv2}, predicts from this crop the azimuth $\phi \in [0^{\circ}, 360^{\circ})$ of the object relative to the viewing ray, which we convert to the yaw prior $\theta_{\text{v}}$ by
\begin{equation}
    \theta_{\text{v}} = \alpha - \phi + 180^{\circ},
    \label{eq:yaw_prior}
\end{equation}
where $\alpha$ is the yaw of the horizontal vector from the camera center to the centroid of $P_o$; all yaws are measured in the horizontal plane of the point-cloud frame.
Because $\phi$ covers the full circle, $\theta_{\text{v}}$ also indicates the front of the object, but only as reliably as the estimator.
We use the prior for car, truck, and bus, whose front is well defined.

We then sample yaw hypotheses $\theta \in [\theta_{\text{v}} - \Delta, \theta_{\text{v}} + \Delta]$ with a half-width $\Delta < 45^{\circ}$.
For each hypothesis, we compute the enclosing rectangle of $P_o$ in the horizontal plane and score it by its edge support, \ie, a weighted count of the points close to an edge of the rectangle; the best hypothesis gives $\theta$, the center, and the observed length and width.
The edge support depends only on the undirected edges, so it does not change when $\theta$ increases by $180^{\circ}$, or by $90^{\circ}$ with length and width exchanged.
The points therefore refine the angle of the box axes, and the prior decides the front and the long axis: if $\theta_{\text{v}}$ errs by less than $\Delta$, the correct yaw lies in the window, and the points refine it if they cover enough of the object; larger errors, such as front--back flips, are not corrected.

Finally, since the points cover only the near side of the object, we set its length, width, and height to at least the size prior of its category and at most 1.2 times it, keep the faces observed by the sensor fixed, and shift the center away from the sensor.
Unlike purely geometric fitting, we do not exchange length and width in this step, since doing so would override the prior.
For other categories, or if the estimator returns no prediction, we use a geometric fit that searches the yaw around the principal axis of the points and selects among rotated candidates by their agreement with the 2D box.
A wrong prior is not detected from a single view; for moving objects, trajectory refinement (\cref{sec:method_temporal}) corrects front--back flips from the direction of motion.

\subsection{3D Recovery and Trajectory Refinement}
\label{sec:method_refine}

\begin{figure}[t]
    \centering
    \includegraphics[width=\linewidth]{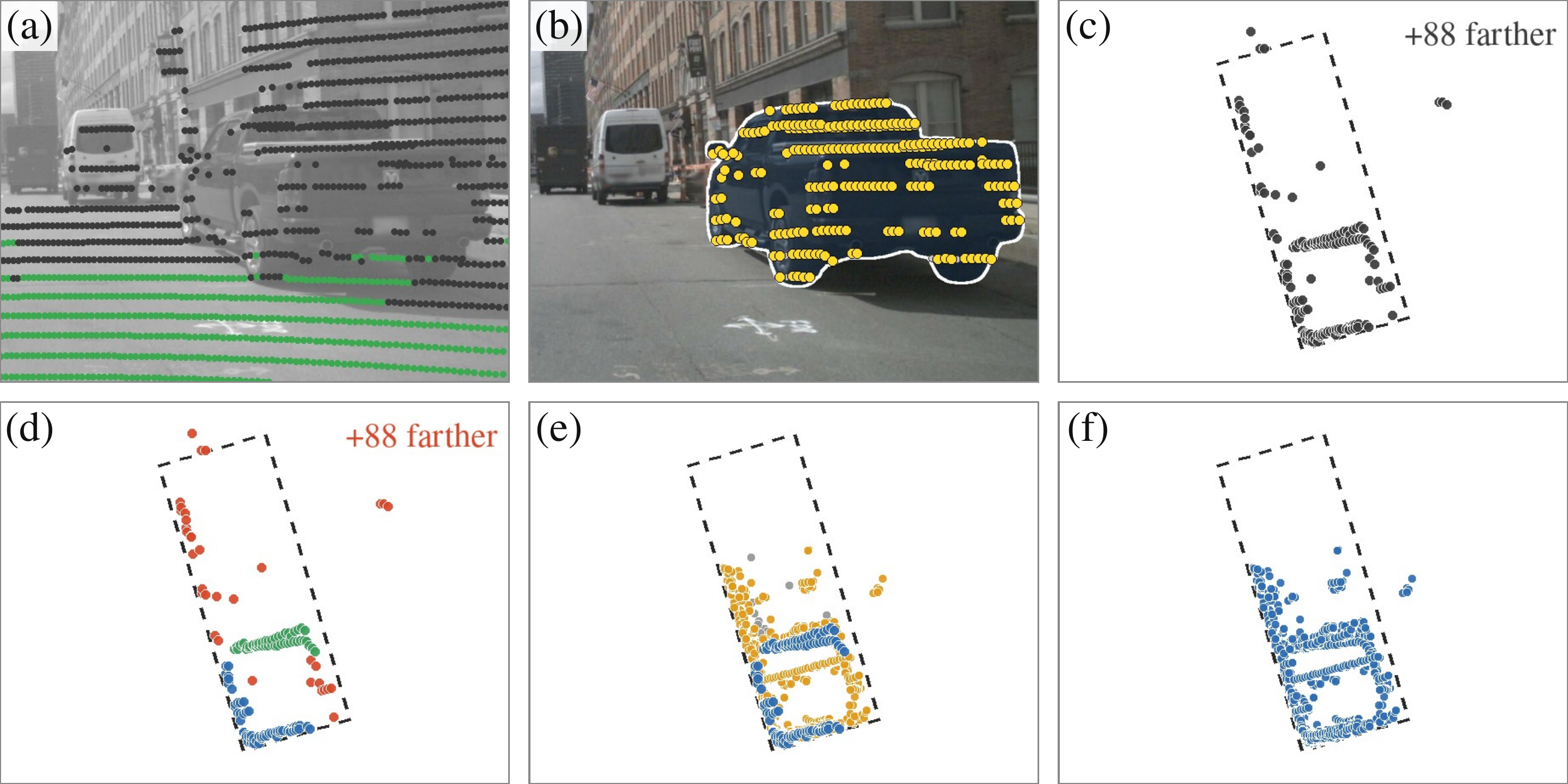}
    \caption{Geometry-aware 3D recovery of a parked car on nuScenes. (a) Ground points (green). (b) Seed points: non-ground points in the instance mask. (c) Many seeds lie on the background (BEV). (d) Clustering keeps the dominant cluster (blue), merges a nearby one (green), and removes the rest (red). (e) Points from neighboring frames are added where they are consistent over time (orange); others are discarded (gray). (f) Instance points $P_o$. Dashed: ground-truth box. ``+88 farther'': seeds beyond the panel.}
    \label{fig:recovery}
\end{figure}

\paragraph{Geometry-aware 3D recovery.}
\label{sec:method_geometry}
Lifting a 2D pseudo-label to 3D is ambiguous: the instance mask $M_o$ defines a viewing frustum, not a set of object points, and the frustum also contains the ground and the background behind the object, which enter through the imprecise mask boundary.
We resolve this ambiguity with two assumptions about the object.
First, an object is a connected body above the ground.
After removing the ground points $G$ (\cref{fig:recovery}a), we form the seed set
\begin{equation}
    S_o = \{\, p \in P \setminus G : \pi(p) \in M_o \,\},
    \label{eq:seeds}
\end{equation}
where $\pi(p)$ is the projection of a point $p$ into the image and $M_o$ is predicted by a promptable segmentation model~\cite{sam2} (\cref{fig:recovery}b,c).
Background points are separated from the object in depth, so we take the dominant spatial cluster of $S_o$~\cite{dbscan} as the object and merge nearby clusters that are split by occlusion (\cref{fig:recovery}d).
Second, in sequential input, a static object occupies the same place in every frame.
A single sweep often covers too little of a static object to reveal its extent or heading, and, unlike a moving object, it has no trajectory that reveals them.
We therefore transform the non-ground points of neighboring frames into the current frame by the ego poses and accept a point only where the space is occupied in the current frame and consistently across the neighboring frames (\cref{fig:recovery}e).
This test selects static structure by construction: a moving object occupies a different place in each frame, so its points fail the test instead of forming ghost copies along its path.
The result is the instance point set $P_o$ (\cref{fig:recovery}f); implementation details are in \cref{sec:supp_recovery}.

\paragraph{Trajectory refinement.}
\label{sec:method_temporal}
Box fitting works per object and per view, so it leaves errors that a single frame cannot resolve: duplicate boxes of an object seen by several cameras, jitter between frames, and front--back flips of the yaw prior (\cref{sec:method_fitting}).
For dynamic objects, whose points are not aggregated, the motion supplies the missing cue.
We therefore estimate one trajectory per object from its noisy per-frame boxes.
To associate the boxes, each camera tracks its 2D pseudo-labels~\cite{zhang2022bytetrack}, the boxes of an object seen by several cameras at the same time are fused into its box of highest quality, and the 2D tracks are merged in 3D, which gives the track IDs $u$ (\cref{sec:method_setup}).
For a track of $T$ frames whose box in frame $t$ has the center $\mathbf{c}_t$ and the observation quality $w_t$, we then estimate the refined centers $\hat{\mathbf{c}} = (\hat{\mathbf{c}}_1, \dots, \hat{\mathbf{c}}_T)$ as
\begin{equation}
    \begin{split}
    \hat{\mathbf{c}} = \arg\min_{\mathbf{x}} \; & \sum_{t=1}^{T} w_t\, \rho\big(\lVert \mathbf{x}_t - \mathbf{c}_t \rVert\big) \\
    & + \lambda \sum_{t=2}^{T-1} \lVert \mathbf{x}_{t+1} - 2\mathbf{x}_t + \mathbf{x}_{t-1} \rVert^2,
    \end{split}
    \label{eq:trajectory}
\end{equation}
where $\mathbf{x} = (\mathbf{x}_1, \dots, \mathbf{x}_T)$ are the candidate centers and $\rho$ is a robust loss that limits the influence of outliers. The second term penalizes the acceleration $\mathbf{x}_{t+1} - 2\mathbf{x}_t + \mathbf{x}_{t-1}$ between consecutive frames, which favors motion at constant velocity, and $\lambda$ weights it.
For a moving track, the direction of motion of $\hat{\mathbf{c}}$ defines the front, and a yaw that points against it is rotated by $180^{\circ}$; short gaps between reliable observations are interpolated.

\iflatexml\else\begin{table*}[t]
\centering
\caption{Pseudo-label quality on the nuScenes validation split (AP$_{3D}$, \%, center-distance matching). Baselines: our reproductions. All methods are zero-shot, \ie, no human labels of the target dataset are used; OpenBox and AutoExpert use the original Grounding DINO weights. Camera only: our method with a point cloud reconstructed by DVGT-1 instead of LiDAR. mAP$_{3D}$ is averaged over all 14 categories. mAP$_{3D}$ and NDS are given in two score settings. Raw score: every label keeps its own score and no label is removed. Thresholded: the labels with a score below a threshold $t$ are removed and the scores of the kept labels are set to 1; $t$ maximizes the mAP$_{3D}$ of each method, giving $t=0.20$ for AutoExpert and $0.50$ for both rows of ours. OpenBox labels have no score, so both settings give the same result. The per-category AP$_{3D}$ uses the raw score. Results with a fine-tuned 2D detector are in \cref{tab:supp_nusc_labels} in \cref{sec:supp_quant}. \textbf{Bold}: best; \underline{underline}: second best among the methods with LiDAR per setting.}
\label{tab:pseudo_label_quality}
\setlength{\tabcolsep}{3pt}
\iflatexml\scriptsize\fi
\resizebox{\linewidth}{!}{%
\begin{tabular}{lcccccccccccccccccc}
\toprule
\multirow{2}{*}{Method} & \multicolumn{2}{c}{Raw score} & \multicolumn{2}{c}{Thresholded} & \multicolumn{5}{c}{Vehicles} & \multicolumn{5}{c}{Persons} & \multicolumn{2}{c}{Two-wheelers} & \multicolumn{2}{c}{Static objects} \\
\cmidrule(lr){2-3}\cmidrule(lr){4-5}\cmidrule(lr){6-10}\cmidrule(lr){11-15}\cmidrule(lr){16-17}\cmidrule(lr){18-19}
 & mAP$_{3D}$ & NDS & mAP$_{3D}$ & NDS & Car & Truck & Bus & Trailer & C.V. & Stroller & Adult & Child & Police & C.W. & Moto. & Bicycle & Cone & Barrier \\
\midrule
\multicolumn{19}{l}{\textit{Zero-shot}} \\
OpenBox~\cite{lee2025openbox} & 6.0 & 15.2 & 6.0 & 15.2 & 18.6 & 6.7 & 17.3 & 0.0 & 2.0 & 0.0 & 11.6 & 0.3 & \underline{1.0} & 3.3 & 6.8 & 4.4 & 11.7 & 0.3 \\
AutoExpert~\cite{ma2025annoguide} & \textbf{19.9} & \underline{24.1} & \underline{11.4} & \underline{18.3} & \underline{42.9} & \textbf{21.2} & \underline{23.7} & \underline{0.1} & \textbf{11.0} & \textbf{4.1} & \textbf{53.3} & \textbf{3.2} & 0.6 & \underline{4.6} & \textbf{38.3} & \underline{20.6} & \textbf{51.4} & \underline{3.3} \\
\textbf{Ours} & \underline{19.5} & \textbf{25.5} & \textbf{15.1} & \textbf{22.2} & \textbf{44.3} & \underline{18.2} & \textbf{30.3} & \textbf{1.8} & \underline{10.1} & \underline{2.5} & \underline{35.1} & \underline{2.0} & \textbf{20.5} & \textbf{16.2} & \underline{28.9} & \textbf{23.0} & \underline{30.0} & \textbf{9.8} \\
\midrule
\multicolumn{19}{l}{\textit{Camera only (point cloud reconstructed by DVGT-1)}} \\
\textbf{Ours} & 13.6 & 16.2 & 8.7 & 12.8 & 29.1 & 11.3 & 18.4 & 1.4 & 4.6 & 1.9 & 19.2 & 0.7 & 15.4 & 6.7 & 17.5 & 16.6 & 24.9 & 23.2 \\
\bottomrule
\end{tabular}}
\end{table*}
\fi

\iflatexml\else\begin{table*}[t]
\centering
\caption{Comparison with open-vocabulary 3D detectors on ScanNet (AP$_{25}$, \%). Since prior methods are evaluated on ScanNet20~\cite{ov3det} or ScanNet18~\cite{votenet}, whose label spaces differ, we report the 14 categories shared by both; mAP$_{25}$ is averaged over these categories, and our inference uses 17 categories of ScanNet20. Zero-shot methods use no 3D annotations of ScanNet. For ours, overlapping boxes of the same category are merged into their enclosing box. \textbf{Bold}: best.}
\label{tab:scannet_comparison}
\footnotesize
\setlength{\tabcolsep}{2.4pt}
\begin{tabular}{l c c cccccccccccccc}
\toprule
Method & Zero-shot & mAP$_{25}$ & Toilet & Bed & Chair & Sofa & Table & Cabinet & Bookshelf & Sink & Bathtub & Refrig. & Desk & Counter & Door & Curtain \\
\midrule
\multicolumn{17}{l}{\textit{Scanned point cloud + posed images}} \\
OV-3DET~\cite{ov3det}              & \ding{55} & 22.9 & 57.3 & 42.3 & 27.1 & 31.5 & 14.2 & 3.0 & 5.6 & 31.6 & 56.3 & 11.0 & 19.7 & 0.3 & 9.6 & 10.5 \\
CoDA~\cite{coda}                   & \ding{55} & 23.9 & 68.1 & 44.1 & 28.7 & 44.6 & 20.2 & 5.3 & 0.1 & 45.3 & 50.5 & 6.6 & 12.4 & 0.7 & 8.0 & 0.0 \\
OV-Uni3DETR~\cite{ovuni3detr}      & \ding{55} & 30.3 & 86.1 & 50.5 & 28.1 & 31.5 & 24.0 & 6.6 & 12.2 & \textbf{54.6} & 63.7 & 14.4 & 30.5 & 1.0 & 1.0 & 19.9 \\
Zoo3D$_1$~\cite{lemeshko2025zoo3d} & \ding{55} & 38.1 & 78.4 & 54.4 & \textbf{74.4} & 65.5 & 19.1 & 14.1 & 32.3 & 27.3 & \textbf{64.6} & 57.5 & 10.7 & 0.2 & 27.4 & 8.0 \\
Zoo3D$_0$~\cite{lemeshko2025zoo3d} & \ding{51} & 36.3 & \textbf{91.1} & 51.2 & 53.4 & 60.5 & 20.2 & 12.9 & 41.9 & 25.7 & 50.0 & 50.5 & 11.2 & 0.1 & 21.1 & 18.2 \\
\textbf{Ours}                      & \ding{51} & \textbf{51.0} & 87.0 & \textbf{78.8} & 69.8 & \textbf{79.0} & \textbf{34.4} & \textbf{27.0} & \textbf{49.5} & 47.6 & 44.0 & \textbf{59.6} & \textbf{45.9} & \textbf{27.2} & \textbf{34.9} & \textbf{29.4} \\
\midrule
\multicolumn{17}{l}{\textit{Posed images only (point cloud reconstructed by DUSt3R)}} \\
\textbf{Ours}                      & \ding{51} & 40.9 & 80.0 & 75.9 & 51.0 & 64.4 & 33.5 & 11.9 & 38.4 & 34.5 & 48.4 & 52.8 & 35.5 & 15.2 & 15.9 & 15.7 \\
\bottomrule
\end{tabular}
\end{table*}
\fi

\iflatexml\else\begin{table}[t]
\centering
\caption{Pseudo-label quality on WOD (LEVEL\_1 AP$_{3D}$, \%), scored on 15{,}947 training frames (every 10th frame of 798 segments); no detector is trained. Baselines: our reproductions. All methods are zero-shot; orig.: original Grounding DINO weights. Without $^{\ast}$: objects with their center in the camera views; $^{\ast}$: all objects (360$^\circ$), where CPD boxes fill the region outside the camera views for OpenBox and ours. $t$: score threshold, chosen per method as in \cref{tab:pseudo_label_quality}; OpenBox labels have no score. Results with a fine-tuned 2D detector are in \cref{tab:supp_wod_labels} in \cref{sec:supp_quant}. \textbf{Bold}: best per GT region.}
\label{tab:wod_labels}
\footnotesize
\setlength{\tabcolsep}{2.4pt}
\resizebox{\linewidth}{!}{%
\begin{tabular}{l c cc cc cc}
\toprule
\multirow{2}{*}{Labels} & \multirow{2}{*}{$t$} & \multicolumn{2}{c}{Vehicle} & \multicolumn{2}{c}{Pedestrian} & \multicolumn{2}{c}{Cyclist} \\
\cmidrule(lr){3-4} \cmidrule(lr){5-6} \cmidrule(lr){7-8}
& & IoU$_{0.5}$ & IoU$_{0.7}$ & IoU$_{0.3}$ & IoU$_{0.5}$ & IoU$_{0.3}$ & IoU$_{0.5}$ \\
\midrule
CPD~\cite{cpd} & 0.6 & 13.9 & 6.0 & 5.4 & \textbf{3.8} & 0.6 & 0.5 \\
CPD$^{\ast}$~\cite{cpd} & 0.6 & 15.6 & 6.9 & 4.9 & \textbf{3.5} & \textbf{0.6} & \textbf{0.5} \\
OpenBox~\cite{lee2025openbox} (orig.) & -- & 15.0 & 3.2 & \textbf{18.2} & 3.1 & 0.0 & 0.0 \\
OpenBox$^{\ast}$~\cite{lee2025openbox} (orig.) & -- & 12.2 & 3.1 & \textbf{10.8} & 2.3 & 0.1 & 0.1 \\
\textbf{Ours} & 0.7 & \textbf{32.0} & \textbf{7.8} & 12.5 & 2.2 & \textbf{3.2} & \textbf{0.7} \\
\textbf{Ours}$^{\ast}$ & 0.7 & \textbf{26.0} & \textbf{8.0} & 7.1 & 1.5 & \textbf{0.6} & 0.3 \\
\bottomrule
\end{tabular}}
\end{table}
\fi

\section{Experiments}

\subsection{Experimental Setup}
\label{sec:exp_setup}

\paragraph{Datasets and evaluation.}
\label{sec:exp_datasets}
We score the pseudo-labels directly against the ground truth on four datasets (details in \cref{sec:supp_datasets}).
On nuScenes~\cite{caesar2020nuscenes}, we prompt the 18 categories of the detection taxonomy on the validation split and report AP$_{3D}$ with center-distance matching on the 14 evaluated categories.
On the Waymo Open Dataset~\cite{sun2020waymo} (WOD), we annotate \textit{vehicle}, \textit{pedestrian}, and \textit{cyclist} on 15{,}947 training frames and report LEVEL\_1 AP$_{3D}$.
On ScanNet~\cite{scannet}, we prompt 17 of the 20 categories of ScanNet20~\cite{ov3det} on its 312 validation scenes and report AP$_{25}$ on the 14 categories shared with ScanNet18~\cite{votenet}, with axis-aligned boxes built on the mesh instead of box fitting (\cref{sec:supp_datasets}).
Since no public dataset provides synchronized images, LiDAR, and 3D boxes from a UAV, we collect one in CARLA-Air~\cite{carlaair} and report AP$_{3D}$ of \textit{vehicle} on 1{,}060 keyframes of 24 validation scenes.
Unless stated otherwise, all datasets are annotated zero-shot; in the image-only setting, the point cloud is reconstructed by DVGT-1~\cite{dvgt} on nuScenes and DUSt3R~\cite{dust3r} on ScanNet.
Results with an optional 2D detector fine-tuned on human-annotated 2D boxes are in \cref{sec:supp_quant}.
We reproduce all baselines on nuScenes and the UAV dataset under the same protocol.
Each pipeline scores its labels differently, and these scores strongly affect mAP by ordering the labels on the precision--recall curve.
To compare labels, not score functions, we also threshold: labels scored below $t$, which maximizes each method's mAP$_{3D}$, are removed and the rest get score 1, as training discards scores.

\paragraph{Implementation details.}
\label{sec:exp_impl}
We use Grounding DINO~\cite{liu2023groundingdino} (Swin-T~\cite{liu2021swin}) as the open-vocabulary detector, Qwen3-VL-8B~\cite{qwen3vl} as the verifier, SAM~2.1~\cite{sam2} (Hiera-L~\cite{ryali2023hiera}) for segmentation, and Orient Anything V2~\cite{orientanythingv2} for orientation, with an IoU threshold of $\tau_{\text{nms}} = 0.7$ for class-agnostic NMS and a verification threshold of $\tau_{\text{v}} = 0.6$ (\cref{sec:supp_models}).

\subsection{Comparison Results}
\label{sec:exp_comparison}
\iflatexml

\begin{table}[t]
\centering
\caption{Pseudo-label quality on WOD (LEVEL\_1 AP$_{3D}$, \%), scored on 15{,}947 training frames (every 10th frame of 798 segments); no detector is trained. Baselines: our reproductions. All methods are zero-shot; orig.: original Grounding DINO weights. Without $^{\ast}$: objects with their center in the camera views; $^{\ast}$: all objects (360$^\circ$), where CPD boxes fill the region outside the camera views for OpenBox and ours. $t$: score threshold, chosen per method as in \cref{tab:pseudo_label_quality}; OpenBox labels have no score. Results with a fine-tuned 2D detector are in \cref{tab:supp_wod_labels} in \cref{sec:supp_quant}. \textbf{Bold}: best per GT region.}
\label{tab:wod_labels}
\footnotesize
\setlength{\tabcolsep}{2.4pt}
\resizebox{\linewidth}{!}{%
\begin{tabular}{l c cc cc cc}
\toprule
\multirow{2}{*}{Labels} & \multirow{2}{*}{$t$} & \multicolumn{2}{c}{Vehicle} & \multicolumn{2}{c}{Pedestrian} & \multicolumn{2}{c}{Cyclist} \\
\cmidrule(lr){3-4} \cmidrule(lr){5-6} \cmidrule(lr){7-8}
& & IoU$_{0.5}$ & IoU$_{0.7}$ & IoU$_{0.3}$ & IoU$_{0.5}$ & IoU$_{0.3}$ & IoU$_{0.5}$ \\
\midrule
CPD~\cite{cpd} & 0.6 & 13.9 & 6.0 & 5.4 & \textbf{3.8} & 0.6 & 0.5 \\
CPD$^{\ast}$~\cite{cpd} & 0.6 & 15.6 & 6.9 & 4.9 & \textbf{3.5} & \textbf{0.6} & \textbf{0.5} \\
OpenBox~\cite{lee2025openbox} (orig.) & -- & 15.0 & 3.2 & \textbf{18.2} & 3.1 & 0.0 & 0.0 \\
OpenBox$^{\ast}$~\cite{lee2025openbox} (orig.) & -- & 12.2 & 3.1 & \textbf{10.8} & 2.3 & 0.1 & 0.1 \\
\textbf{Ours} & 0.7 & \textbf{32.0} & \textbf{7.8} & 12.5 & 2.2 & \textbf{3.2} & \textbf{0.7} \\
\textbf{Ours}$^{\ast}$ & 0.7 & \textbf{26.0} & \textbf{8.0} & 7.1 & 1.5 & \textbf{0.6} & 0.3 \\
\bottomrule
\end{tabular}}
\end{table}

\fi

\begin{table}[!tb]
\centering
\caption{Pseudo-label quality on our UAV dataset (AP$_{3D}$ of \textit{vehicle}, \%). Baselines: our reproductions; no method uses labels. Score settings as in \cref{tab:pseudo_label_quality}. \textbf{Bold}: best; \underline{underline}: second best.}
\label{tab:pseudo_label_quality_drone}
\small
\setlength{\tabcolsep}{4pt}
\resizebox{\linewidth}{!}{%
\begin{tabular}{llccccc}
\toprule
\multirow{2}{*}{Method} & \multirow{2}{*}{Modality} & \multicolumn{2}{c}{Raw score} & \multirow{2}{*}{$t$} & \multicolumn{2}{c}{Thresholded} \\
\cmidrule(lr){3-4}\cmidrule(lr){6-7}
 & & IoU$_{0.5}$ & IoU$_{0.7}$ & & IoU$_{0.5}$ & IoU$_{0.7}$ \\
\midrule
MODEST~\cite{modest}           & LiDAR        & 8.7 & 5.6 & -- & 8.7 & 5.6 \\
CPD~\cite{cpd}                 & LiDAR        & 25.2 & 17.4 & 0.55 & 22.1 & 14.3 \\
OpenBox~\cite{lee2025openbox}  & LiDAR + Cam. & 22.9 & 9.2 & -- & 22.9 & 9.2 \\
UNION~\cite{lentsch2025union}  & LiDAR + Cam. & 29.1 & \underline{22.9} & -- & 29.1 & \underline{22.9} \\
AutoExpert~\cite{ma2025annoguide} & LiDAR + Cam. & \underline{43.4} & 2.9 & 0.35 & \underline{30.6} & 2.0 \\
\textbf{Ours}                  & LiDAR + Cam. & \textbf{66.7} & \textbf{39.6} & 0.60 & \textbf{59.2} & \textbf{28.9} \\
\bottomrule
\end{tabular}}
\end{table}

\begin{figure*}[t]
\centering
\iflatexml
\includegraphics[width=\linewidth]{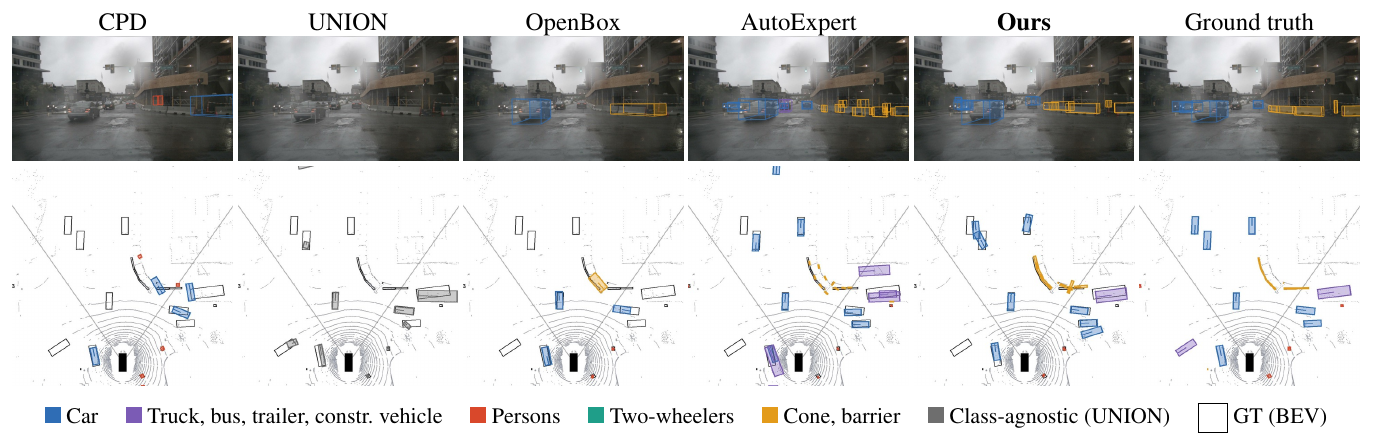}
\else
\setlength{\tabcolsep}{1pt}
\renewcommand{\arraystretch}{0.6}
\begin{tabular}{cccccc}
\small CPD & \small UNION & \small OpenBox & \small AutoExpert & \small \textbf{Ours} & \small Ground truth \\
\includegraphics[width=0.157\textwidth]{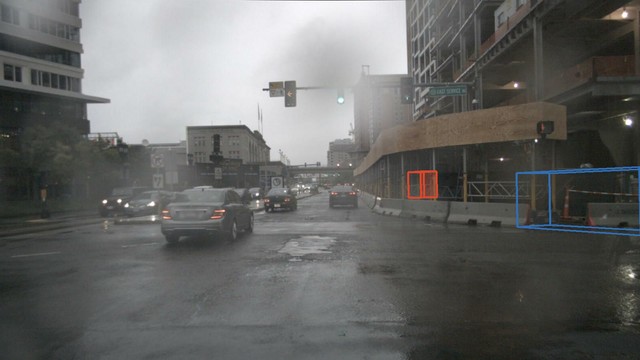} & \includegraphics[width=0.157\textwidth]{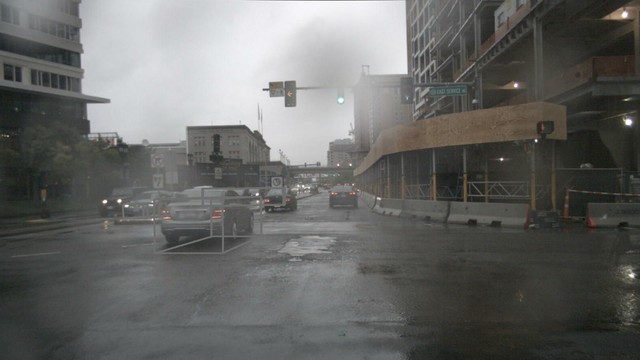} & \includegraphics[width=0.157\textwidth]{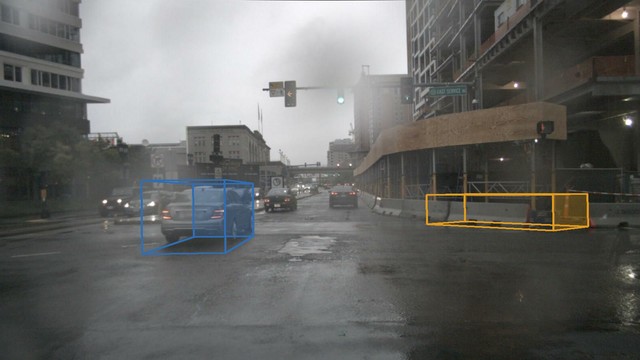} & \includegraphics[width=0.157\textwidth]{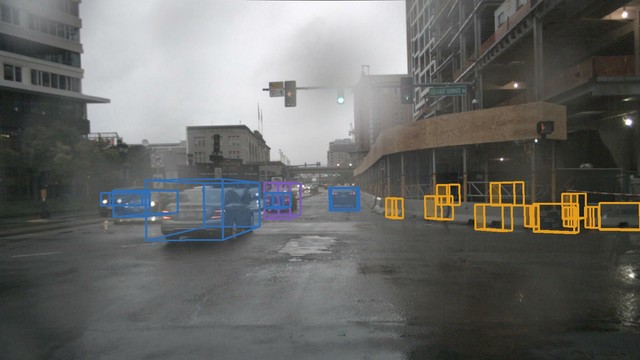} & \includegraphics[width=0.157\textwidth]{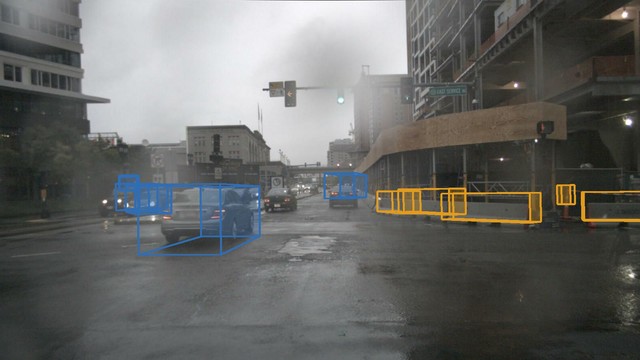} & \includegraphics[width=0.157\textwidth]{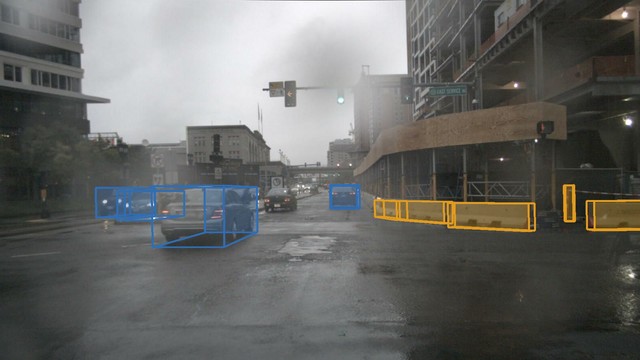} \\
\includegraphics[width=0.157\textwidth]{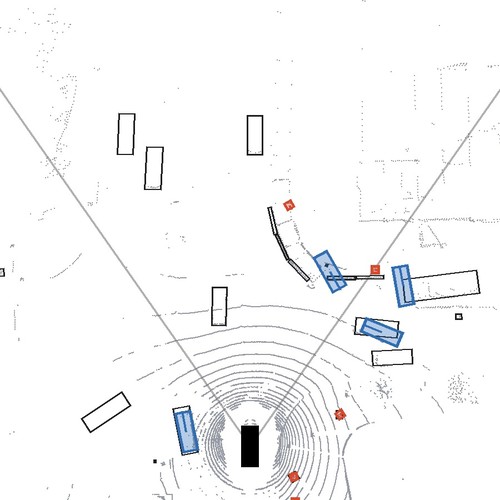} & \includegraphics[width=0.157\textwidth]{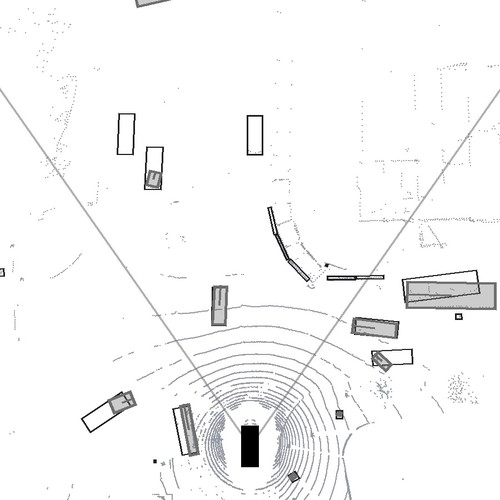} & \includegraphics[width=0.157\textwidth]{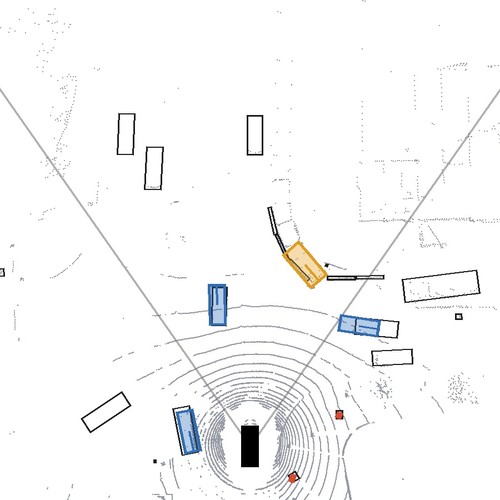} & \includegraphics[width=0.157\textwidth]{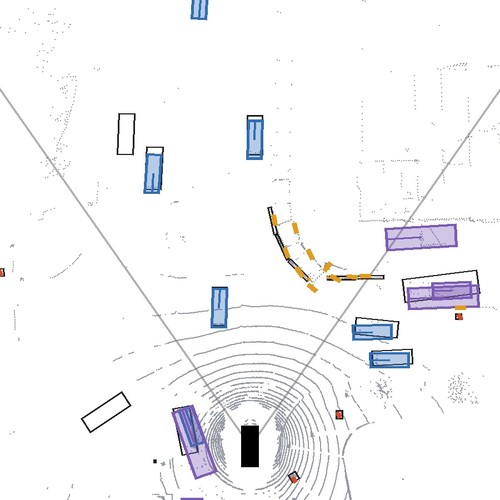} & \includegraphics[width=0.157\textwidth]{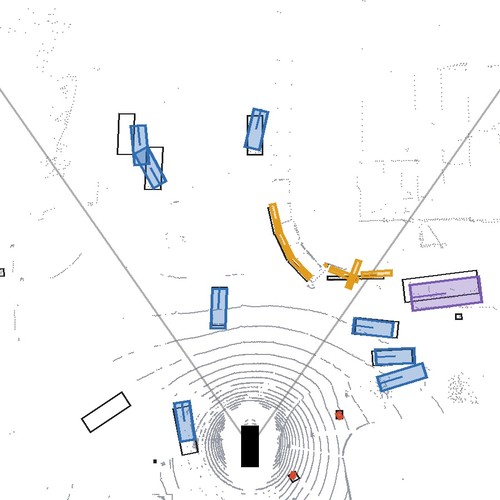} & \includegraphics[width=0.157\textwidth]{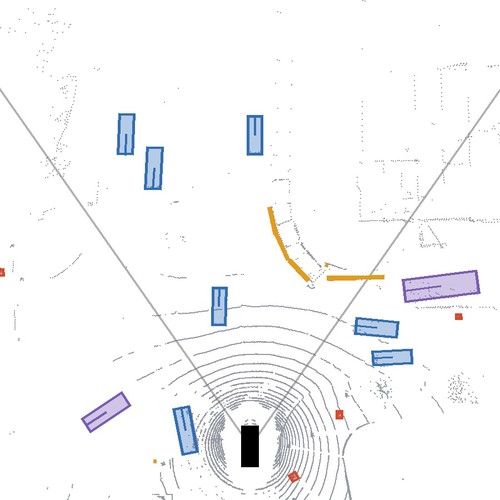} \\
\end{tabular}
\\[3pt]\qlegend
\fi
\caption{Pseudo-labels of all methods on nuScenes scene-0904 (rain, barriers along a construction site). Top: CAM\_FRONT. Bottom: bird's-eye view (ego at the bottom, gray: field of view of CAM\_FRONT, black: ground truth). AutoExpert: boxes with score $\geq 0.2$. A second keyframe is in \cref{fig:supp_qual_nuscenes} in \cref{sec:supp_qual}.}
\label{fig:qual_nuscenes}
\end{figure*}

\paragraph{nuScenes.}
\cref{tab:pseudo_label_quality} compares the pseudo-labels on the nuScenes validation split.
In the zero-shot setting with thresholded scores, our method reaches 15.1 mAP$_{3D}$ over 14 categories, 3.7 points higher than AutoExpert~\cite{ma2025annoguide} and 9.1 points higher than OpenBox~\cite{lee2025openbox}.
With raw scores, it reaches 19.5 mAP$_{3D}$, 0.4 points lower than AutoExpert, and the highest NDS (25.5 \vs 24.1); it is the best zero-shot method in 7 of the 14 categories.
The largest gains over the best zero-shot baseline appear for fine-grained persons, \eg, \textit{police officer} and \textit{construction worker}, which open-vocabulary 2D detectors often confuse with related classes.
The rare categories \textit{trailer}, \textit{stroller}, and \textit{child} remain difficult for our method, with AP$_{3D}$ of at most 2.5.
Without LiDAR, using a point cloud reconstructed by DVGT-1, our method still reaches 8.7 mAP$_{3D}$ with thresholded scores (13.6 with raw scores), higher than the 6.0 of OpenBox with LiDAR.
Because CPD, MODEST, and UNION annotate at most three categories, we also evaluate all methods class-agnostically (\cref{tab:agnostic} in \cref{sec:supp_quant}).
Our pseudo-labels reach 42.5 AP, close to the 44.1 of AutoExpert and more than twice that of OpenBox and UNION.

\paragraph{Waymo.}
\cref{tab:wod_labels} scores the pseudo-labels on WOD.
In the zero-shot setting, our labels reach 32.0 AP$_{3D}$ for \textit{vehicle} at IoU 0.5 in the camera frustum, compared with 15.0 for OpenBox (orig.); with raw scores, they reach 41.0, against 24.4 for CPD (\cref{tab:supp_wod_labels} in \cref{sec:supp_quant}).
For all objects (360$^\circ$), with CPD boxes outside the camera views, our labels remain the best for \textit{vehicle}.
With zero-shot 360$^\circ$ labels, Voxel R-CNN trained on ours reaches 56.6, 25.7, and 1.4 AP$_{3D}$ for \textit{vehicle}, \textit{pedestrian}, and \textit{cyclist} on the validation split (\cref{tab:wod} in \cref{sec:supp_quant}), below OpenBox (orig.), also trained on zero-shot 360$^\circ$ labels, for \textit{vehicle} and \textit{pedestrian}.

\paragraph{ScanNet.}
\cref{tab:scannet_comparison} compares our method with open-vocabulary 3D detectors on the 14 categories shared by ScanNet20 and ScanNet18.
Without any training, our method reaches 51.0 mAP$_{25}$, 14.7 points higher than the zero-shot Zoo3D$_0$~\cite{lemeshko2025zoo3d} and 12.9 points higher than the trained Zoo3D$_1$, and it is the best in 10 of the 14 categories.
The gains are largest for categories that the baselines rarely detect, such as \textit{cabinet} (27.0 \vs 14.1), \textit{desk} (45.9 \vs 30.5), and \textit{counter} (27.2 \vs 1.0).
Our method remains behind on \textit{toilet}, \textit{chair}, \textit{sink}, and \textit{bathtub}.
With a point cloud reconstructed by DUSt3R from the posed images, our method still reaches 40.9 mAP$_{25}$, which exceeds all baselines that use the scanned point cloud.

\begin{table}[!tb]
\centering
\caption{Ablation on nuScenes val; each row removes one component. $\Delta$: change in mAP$_{3D}$ (\%). Full model: Ours (ft.\ YOLO) of \cref{tab:supp_nusc_labels} in \cref{sec:supp_quant}.}
\label{tab:ablation_components}
\small
\setlength{\tabcolsep}{6pt}
\begin{tabular}{lcc}
\toprule
Configuration & mAP$_{3D}$ & $\Delta$ \\
\midrule
\textbf{Full model} & \textbf{24.6} & -- \\
\midrule
\multicolumn{3}{l}{\textit{2D pseudo-labels}} \\
\quad w/o VLM verification             & 20.7 & $-3.9$ \\
\quad w/o target-domain adaptation     & 19.5 & $-5.1$ \\
\midrule
\multicolumn{3}{l}{\textit{3D boxes}} \\
\quad w/o visual orientation prior     & 24.1 & $-0.5$ \\
\quad w/o prior-guided box correction  & 22.5 & $-2.1$ \\
\quad w/o multi-frame aggregation      & 21.6 & $-3.0$ \\
\quad w/o trajectory refinement        & 22.6 & $-2.0$ \\
\bottomrule
\end{tabular}
\end{table}

\paragraph{UAV dataset.}
\cref{tab:pseudo_label_quality_drone} evaluates aerial views, whose viewpoint and point density differ from driving data.
With raw scores, our method reaches 66.7 and 39.6 AP$_{3D}$ for \textit{vehicle} at IoU 0.5 and 0.7, well above AutoExpert~\cite{ma2025annoguide} and UNION~\cite{lentsch2025union}, the best baselines at each IoU, and it remains the best with thresholded scores.
AutoExpert drops sharply at IoU 0.7, so its boxes are coarsely localized.
MODEST, built for ground-level driving, has the lowest AP.

\paragraph{Qualitative comparison.}
\cref{fig:qual_nuscenes} shows that the methods differ mainly in category coverage: CPD and UNION annotate no cones or barriers, and OpenBox outputs few boxes.
Of the 29 ground-truth objects, counted as matched if a pseudo-label of any category lies within 2\,m, ours match 19, against 7 for CPD, 10 for UNION, and 7 for OpenBox.
AutoExpert matches 22 but outputs 53 boxes, against 22 for ours, many of them duplicates or oversized.
Our errors include crossing boxes on the corner barriers.

\subsection{Ablation Studies}
\label{sec:exp_ablation}

\paragraph{Component analysis.}
\cref{tab:ablation_components} removes one component at a time on nuScenes.
Removing VLM verification costs 3.9 points, since false positives and wrong labels propagate into the 3D boxes.
In the 3D stage, multi-frame point aggregation ($-3.0$) and trajectory refinement ($-2.0$) both contribute, which shows that sparse single-frame points benefit from multi-frame evidence.
Removing the prior-guided box correction, \ie, the completion of the fitted box to the category size prior, costs 2.1 points: boxes fitted only to the visible points are too small, and their centers are biased toward the sensor.
Removing the visual orientation prior costs only 0.5 points, because center-distance matching reflects yaw errors only through the box center.

\begin{table}[!tb]
\centering
\caption{Source of the yaw prior (car, truck, bus; 30 nuScenes val scenes). Yaw error of matched boxes: median, share above $30^{\circ}$, and median with $\leq 20$ points (Sparse). AP: mean nuScenes AP of the three classes. All priors use a $\pm15^{\circ}$ yaw search. OE: orientation estimator.}
\label{tab:yaw_prior}
\small
\setlength{\tabcolsep}{4pt}
\begin{tabular}{l cccc}
\toprule
Yaw prior & Med.\,($^{\circ}$) & $>30^{\circ}$\,(\%) & Sparse\,($^{\circ}$) & AP \\
\midrule
None (geometric fit)    & 80.3 & 55.3 & 87.9 & 31.0 \\
VLM, 4 views            & 17.6 & 40.9 & 26.8 & 28.9 \\
OE, 4 views             & 12.3 & 29.1 & 17.6 & 28.8 \\
\textbf{OE, continuous (ours)} & \textbf{2.5} & \textbf{15.4} & \textbf{6.7} & \textbf{32.7} \\
\bottomrule
\end{tabular}
\end{table}

\paragraph{Orientation prior.}
\cref{tab:yaw_prior} keeps the 2D boxes of AutoExpert, our masks, and our fitting, and changes only the prior: four views from Qwen3-VL-8B prompted as in AutoExpert, the same four views from the orientation estimator, or its continuous azimuth.
The continuous azimuth lowers the median yaw error from 17.6$^{\circ}$ with the VLM views to 2.5$^{\circ}$, and from 26.8$^{\circ}$ to 6.7$^{\circ}$ on sparse objects.
The VLM is Qwen3-VL-8B, not GPT-4o~\cite{openai2024gpt4o}, and only the yaw is searched, not the joint position and yaw of AutoExpert.

\section{Conclusion}
\label{sec:conclusion}

We presented AnnoAnything3D, which annotates open-vocabulary categories with 3D boxes by recognizing objects in 2D and localizing them with LiDAR or reconstructed points.
With the same models and settings, it turns zero-shot 2D predictions into 3D labels in driving, indoor, and aerial scenes by removing semantic errors before lifting, removing geometric noise in 3D and over time, and constraining orientation by appearance; its gains over prior methods are largest on ScanNet, Waymo, and the UAV dataset.
Small, distant, and heavily occluded objects and rare novel categories remain difficult.

\clearpage
\section*{LLM Usage Statement}
We used GPT Astra and Claude Opus 5.5 to polish the language of the paper and the appendix.
We used an LLM-based agent to help draw the schematic figures.
We used Claude Opus 5.5 to help write the experiment code, including the evaluation scripts and the controlled study of the yaw prior.
The authors checked all text, figures, code, and results.
The VLMs in our method (\cref{sec:method}) are components of the approach, not writing aids.

{
    \small
    \bibliographystyle{plainnat}
    \bibliography{main}
}

\makeappendixtitle
\appendix
\makeatletter\setlength{\@fptop}{0pt}\setlength{\@dblfptop}{0pt}\makeatother
\section{Method Details}
\label{sec:supp_method}

\subsection{Target-Domain Adaptation}
\label{sec:supp_adapt}
\label{sec:method_self_evolution}

\begin{figure}[t]
    \centering
    \includegraphics[width=\linewidth]{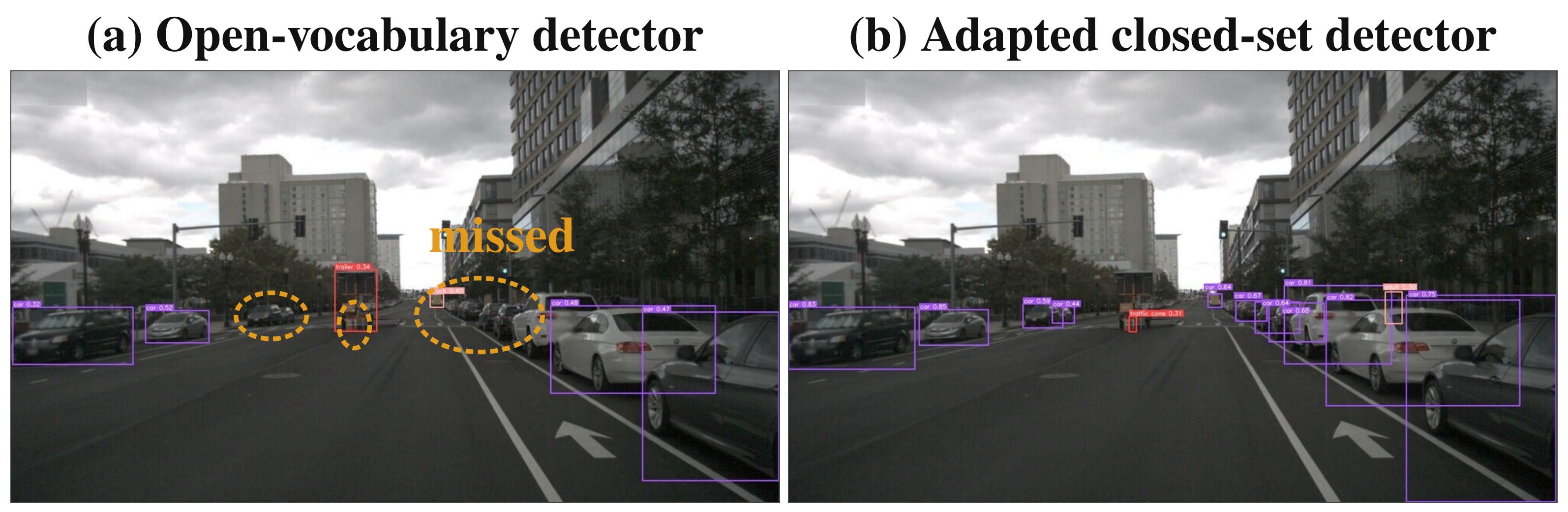}
    \caption{Detections of (a) the frozen open-vocabulary detector and (b) a closed-set detector trained on the target domain, on the same nuScenes image. Distant cars and a traffic cone missed by the open-vocabulary detector (dashed circles) are detected by the closed-set detector.}
    \label{fig:ov_vs_closed}
\end{figure}

Open-vocabulary detectors are pretrained on web-scale image-text data and generalize to arbitrary category names, but they are not adapted to the target domain, whose viewpoints, object scales, and imaging conditions differ from those of web images.
As a result, their recall on the target domain is limited: they frequently miss small, distant, and occluded objects (\cref{fig:ov_vs_closed}).
Verification cannot recover such misses, since it only acts on existing candidates.
Fine-tuning the open-vocabulary detector itself would close this domain gap but risks degrading its ability to recognize arbitrary categories.
We therefore keep the open-vocabulary detector frozen for category coverage and adapt a closed-set detector to the target domain for high recall.

The adaptation proceeds in two stages.
In the first stage, the closed-set detector is trained on the human-annotated 2D labels of the base categories, which adapts it to the target domain but limits it to these categories.
In the second stage, it is fine-tuned on target-domain images with the verified pseudo-labels, which extends it to all categories in $\mathcal{C}$.
To build this training set, boxes are clipped to the image, aliases are mapped to their canonical categories, candidates rejected by the VLM are discarded, and images without any remaining object are retained as negative examples.
On images with manual labels, the manual labels of the base categories are kept, and pseudo-labels are added only for the novel categories.
After each stage, the adapted detector runs alongside the open-vocabulary detector, and their candidates are merged by NMS before verification (\cref{sec:method_vlm}); after the second stage, the novel categories thus also benefit from its higher recall.
The second stage can be repeated with the improved pseudo-labels; we use a single round in our experiments.
In the zero-shot setting, no base labels are available, and the closed-set detector is omitted.

On nuScenes, YOLO11x~\cite{yolo11} is initialized from COCO~\cite{lin2014coco}, trained in stage~1 on 10{,}000 training images with the projected ground-truth boxes of the 9 base categories, and fine-tuned in stage~2 on the same images with pseudo-labels of the 5 novel categories and on further pseudo-labeled images.
Both stages use an image size of 960, a batch size of 8, AdamW~\cite{loshchilov2019adamw} with a learning rate of $5 \times 10^{-4}$ and a cosine schedule to $0.05$ times this rate, the first 10 layers frozen, and no mosaic augmentation in the last 10 epochs.

\subsection{3D Recovery and Box Fitting}
\label{sec:supp_recovery}

\paragraph{Instance points.}
LiDAR returns within 2.3\,m of the sensor are removed, and ground points are removed per cell of $5(1 + 0.02|x|)$\,m by a RANSAC~\cite{fischler1981ransac} plane (inlier distance 0.08\,m, tilt at most $25^\circ$) fitted to the lowest points of the cell.
A point is a seed of an object if it projects into the SAM mask of the object; objects with fewer than 5 seeds are discarded.
The seeds are clustered by DBSCAN~\cite{dbscan} with an adaptive radius in $[0.1, 1.0]$\,m; the largest cluster is kept, together with the second largest if it is close, and is grown within a region of interest given by the mask and the depth range of the seeds.
For sequential input, the non-ground points of the 6 previous and 6 next sweeps ($\pm 3$ on WOD) are transformed into the current frame and voxelized at 1.0\,m.
A voxel is added only if it is occupied in the current frame, observed in at least 2 support sweeps, and not dominated by one sweep (normalized entropy of the per-sweep point counts $\geq 0.35$).

\paragraph{Orientation prior.}
The prior is applied to \textit{car}, \textit{truck}, and \textit{bus}; on \textit{trailer}, it lowered the AP.
The crop is the 2D box enlarged by 15\% on each side, with the pixels outside the SAM mask set to white, and resized to $518 \times 518$; $\phi$ is the arg max of the first 360 output bins of Orient Anything V2.

\paragraph{Box fitting.}
For a yaw hypothesis $\theta$, the points are rotated into the box frame, the rectangle is given by the 1st and 99th percentiles of their coordinates, and the edge support is
\begin{equation}
    S(\theta) = \textstyle\sum_{i:\, d_i \leq \beta} \exp\!\big(-(d_i/\beta)^2\big), \qquad \beta = 0.08\,\text{m},
    \label{eq:supp_edge}
\end{equation}
where $d_i$ is the distance of point $i$ to the nearest edge.
With the prior, 31 hypotheses within $\pm 15^\circ$ of $\theta_{\text{v}}$ are evaluated.
Without it, 61 hypotheses within $\pm 30^\circ$ of the principal axis are evaluated, length and width are swapped if this fits the category prior better, and the box is selected among further hypotheses by a score that combines the IoU of the projected box with the 2D box, the fraction of points inside, and the BEV occupancy; this score is also the box-fit score $s_{\text{3D}}$.
Each dimension is then set to $\min(\max(l, L), 1.2L)$, so that the prior (\cref{tab:supp_priors}) acts as a lower bound and 1.2 times the prior as an upper bound, while the faces nearest to the sensor and the bottom face stay fixed.

\begin{table}[!tb]
\centering
\caption{Size priors $(L, W, H)$ in meters on nuScenes. On the UAV dataset, the priors of \textit{car}, \textit{adult}, and \textit{bicycle} are used for \textit{vehicle}, \textit{pedestrian}, and \textit{cyclist}.}
\label{tab:supp_priors}
\footnotesize
\setlength{\tabcolsep}{3pt}
\begin{tabular}{lc lc}
\toprule
Category & $L / W / H$ & Category & $L / W / H$ \\
\midrule
Car & 4.60 / 1.90 / 1.60 & Adult & 0.80 / 0.60 / 1.70 \\
Truck & 8.00 / 2.60 / 3.50 & Child & 0.80 / 0.60 / 1.20 \\
Bus & 12.00 / 2.55 / 3.20 & Police officer & 0.80 / 0.60 / 1.70 \\
Trailer & 10.00 / 2.60 / 3.50 & Constr.\ worker & 0.80 / 0.60 / 1.70 \\
Constr.\ vehicle & 8.00 / 2.60 / 4.00 & Stroller & 1.00 / 0.60 / 1.05 \\
Motorcycle & 2.20 / 0.70 / 1.40 & Traffic cone & 0.40 / 0.40 / 0.70 \\
Bicycle & 1.80 / 0.60 / 1.50 & Barrier & 3.50 / 0.80 / 1.00 \\
\bottomrule
\end{tabular}
\end{table}

\paragraph{Trajectory refinement.}
Each camera runs ByteTrack on its 2D pseudo-labels, and the category of a track is the majority vote of its labels.
Each 3D box receives a quality that combines $s_{\text{3D}}$, the detector confidence, the number of instance points, and its temporal consistency.
At each timestamp, boxes from different cameras are fused if they pass category-specific gates on BEV IoU, center distance, size ratio, and yaw difference, and each cluster keeps its box of highest quality.
Tracks of the same category are joined if they overlap or one continues the other within 5 frames, and short tracks of low quality are removed.
The centers of tracks with at least 4 boxes are smoothed with a second-order smoothness penalty and robust outlier terms.
A static vehicle track, which moves at most 3\,m, receives one heading; a moving track has $180^\circ$ flips against its motion corrected; gaps of up to 2 frames are interpolated.

\subsection{Models and 2D Pseudo-Labels}
\label{sec:supp_models}

\paragraph{Models.}
Grounding DINO (Swin-T) runs with box and text thresholds of 0.3 (0.25 on the UAV dataset), and the closed-set detector YOLO11x with the defaults of Ultralytics (confidence 0.25, NMS 0.7); their detections are merged by class-agnostic NMS at an IoU of 0.7.
Qwen3-VL-8B-Instruct runs in bf16 with greedy decoding, SAM~2.1 (Hiera-L) receives one box prompt per object, and Orient Anything V2 is applied to \textit{car}, \textit{truck}, and \textit{bus}.
All models except the closed-set detector are used with their public weights.

\paragraph{Text prompts.}
The Grounding DINO prompt joins the category phrases by periods.
On nuScenes, it contains 20 phrases for the 18 categories of the nuScenes detection taxonomy, of which the 14 evaluated categories are scored; on ScanNet, 17 categories of ScanNet20 and the alias \textit{couch}; on the UAV dataset, eight phrases that are mapped to \textit{vehicle}, \textit{pedestrian}, and \textit{cyclist}.
Before NMS, overlapping boxes of a rider and its two-wheeler (IoU $> 0.1$) are replaced by their enclosing box.
All labels are mapped to canonical categories by an alias table, \eg, \textit{sedan}, \textit{SUV}, \textit{van}, and \textit{pickup} to \textit{car}; labels without a canonical category are discarded.

\paragraph{Verification.}
Candidates with a detector confidence below $\tau_{\text{v}} = 0.6$ are verified.
The crop is the candidate box enlarged by a factor of 1.5 (more for small boxes), with the candidate marked by a red rectangle.
The nuScenes prompt lists the 18 target categories, canonicalization rules (\eg, \textit{pedestrian} to \textit{adult} unless child or occupational cues are clear), and hard constraints for the fine-grained person categories; it does not contain the detector label.
For each crop, the VLM returns whether to keep the candidate and a suggested label, and the candidate is removed, relabeled, or kept accordingly; an answer that cannot be parsed keeps the candidate unchanged.
\cref{fig:supp_prompt} gives the full prompt.

\subsection{Dataset-Specific Settings}
\label{sec:supp_datasets}

\paragraph{nuScenes.}
The pipeline runs on the 20\,Hz sweeps, each paired with the nearest image of every camera, and the 40 keyframes of each scene are evaluated with the class ranges of the official benchmark.
In the fine-tuned setting, the 9 base categories receive 2D labels on 10k training images; \textit{trailer}, \textit{construction vehicle}, \textit{stroller}, \textit{child}, and \textit{construction worker} receive none.

\paragraph{WOD.}
We score the pseudo-labels with LEVEL\_1 AP$_{3D}$ on 15{,}947 training frames, every tenth frame of 798 segments.
In the fine-tuned setting, the closed-set detector uses the official 2D boxes of 10k images.
Following CPD~\cite{cpd}, we also train Voxel R-CNN~\cite{voxelrcnn} on the pseudo-labels with OpenPCDet~\cite{openpcdet} (\cref{tab:wod}).

\begin{table*}[t]
\centering
\caption{Pseudo-label quality on WOD (LEVEL\_1 AP$_{3D}$, \%; baselines: our reproductions), scored against the human annotations of 15{,}947 training frames (every 10th frame of 798 segments); no detector is trained. Full version of \cref{tab:wod_labels} with both score settings and the fine-tuned setting. orig.: original Grounding DINO weights; ft.: 2D detector fine-tuned on human 2D labels. Without $^{\ast}$: objects with their center in the camera views; $^{\ast}$: all objects (360$^\circ$), where CPD boxes fill the region outside the camera views for OpenBox and ours. Raw score: every label keeps its own score and no label is removed. Thresholded: the labels with a score below the threshold $t$ are removed and the scores of the kept labels are set to 1. OpenBox labels have no score, so both settings give the same result. \textbf{Bold}: best per group, setting, and GT region.}
\label{tab:supp_wod_labels}
\setlength{\tabcolsep}{3pt}
\resizebox{\linewidth}{!}{%
\begin{tabular}{lccccccccccccc}
\toprule
\multirow{3}{*}{Labels} & \multicolumn{6}{c}{Raw score} & \multirow{3}{*}{$t$} & \multicolumn{6}{c}{Thresholded} \\
\cmidrule(lr){2-7}\cmidrule(lr){9-14}
 & \multicolumn{2}{c}{Vehicle} & \multicolumn{2}{c}{Pedestrian} & \multicolumn{2}{c}{Cyclist} & & \multicolumn{2}{c}{Vehicle} & \multicolumn{2}{c}{Pedestrian} & \multicolumn{2}{c}{Cyclist} \\
\cmidrule(lr){2-3}\cmidrule(lr){4-5}\cmidrule(lr){6-7}\cmidrule(lr){9-10}\cmidrule(lr){11-12}\cmidrule(lr){13-14}
 & IoU$_{0.5}$ & IoU$_{0.7}$ & IoU$_{0.3}$ & IoU$_{0.5}$ & IoU$_{0.3}$ & IoU$_{0.5}$ & & IoU$_{0.5}$ & IoU$_{0.7}$ & IoU$_{0.3}$ & IoU$_{0.5}$ & IoU$_{0.3}$ & IoU$_{0.5}$ \\
\midrule
\multicolumn{14}{l}{\textit{Zero-shot}} \\
CPD~\cite{cpd} & 24.4 & 11.0 & 10.4 & \textbf{6.3} & 0.7 & 0.6 & 0.6 & 13.9 & 6.0 & 5.4 & \textbf{3.8} & 0.6 & 0.5 \\
CPD$^{\ast}$~\cite{cpd} & 25.9 & 12.0 & 9.7 & \textbf{5.7} & 0.7 & \textbf{0.6} & 0.6 & 15.6 & 6.9 & 4.9 & \textbf{3.5} & \textbf{0.6} & \textbf{0.5} \\
OpenBox~\cite{lee2025openbox} (orig.) & 15.0 & 3.2 & \textbf{18.2} & 3.1 & 0.0 & 0.0 & -- & 15.0 & 3.2 & \textbf{18.2} & 3.1 & 0.0 & 0.0 \\
OpenBox$^{\ast}$~\cite{lee2025openbox} (orig.) & 12.2 & 3.1 & 10.8 & 2.3 & 0.1 & 0.1 & -- & 12.2 & 3.1 & \textbf{10.8} & 2.3 & 0.1 & 0.1 \\
\textbf{Ours} & \textbf{41.0} & \textbf{11.9} & 15.9 & 4.0 & \textbf{6.4} & \textbf{1.5} & 0.7 & \textbf{32.0} & \textbf{7.8} & 12.5 & 2.2 & \textbf{3.2} & \textbf{0.7} \\
\textbf{Ours}$^{\ast}$ & \textbf{36.1} & \textbf{12.6} & \textbf{13.3} & 3.8 & \textbf{1.2} & 0.5 & 0.7 & \textbf{26.0} & \textbf{8.0} & 7.1 & 1.5 & \textbf{0.6} & 0.3 \\
\midrule
\multicolumn{14}{l}{\textit{Fine-tuned 2D detector}} \\
OpenBox~\cite{lee2025openbox} (ft.) & 22.2 & 4.7 & 25.6 & 4.6 & 5.4 & 0.1 & -- & 22.2 & 4.7 & \textbf{25.6} & \textbf{4.6} & 5.4 & 0.1 \\
OpenBox$^{\ast}$~\cite{lee2025openbox} (ft.) & 15.3 & 3.8 & 13.4 & 2.9 & 0.8 & 0.1 & -- & 15.3 & 3.8 & 13.4 & \textbf{2.9} & 0.8 & 0.1 \\
\textbf{Ours} (ft.\ YOLO) & \textbf{43.2} & \textbf{12.1} & \textbf{37.6} & \textbf{6.5} & \textbf{27.8} & \textbf{7.4} & 0.7 & \textbf{32.3} & \textbf{7.6} & 24.6 & 3.2 & \textbf{15.3} & \textbf{3.7} \\
\textbf{Ours}$^{\ast}$ (ft.\ YOLO) & \textbf{36.9} & \textbf{12.6} & \textbf{26.6} & \textbf{5.0} & \textbf{6.3} & \textbf{1.7} & 0.7 & \textbf{26.2} & \textbf{7.7} & \textbf{15.1} & 2.2 & \textbf{3.5} & \textbf{1.1} \\
\bottomrule
\end{tabular}}
\end{table*}

\begin{table}[!tb]
\centering
\caption{Detection results on the WOD validation split (LEVEL\_1 AP$_{3D}$, \%) of Voxel R-CNN trained on pseudo-labels from each method. $^{\dagger}$: results reported by CPD~\cite{cpd}; the other rows are our reproductions. $^{\ast}$: trained on labels of all objects (360$^\circ$), where CPD boxes fill the region outside the camera views. OpenBox and ours are both trained on zero-shot pseudo-labels: orig.: original Grounding DINO weights; $t$: score threshold. \textbf{Bold}: best; \underline{underline}: second best among annotation methods.}
\label{tab:wod}
\setlength{\tabcolsep}{3pt}
\resizebox{\linewidth}{!}{%
\begin{tabular}{ll cc cc cc}
\toprule
\multirow{2}{*}{Method} & \multirow{2}{*}{Modality} & \multicolumn{2}{c}{Vehicle} & \multicolumn{2}{c}{Pedestrian} & \multicolumn{2}{c}{Cyclist} \\
\cmidrule(lr){3-4} \cmidrule(lr){5-6} \cmidrule(lr){7-8}
& & IoU$_{0.5}$ & IoU$_{0.7}$ & IoU$_{0.3}$ & IoU$_{0.5}$ & IoU$_{0.3}$ & IoU$_{0.5}$ \\
\midrule
DBSCAN$^{\dagger}$~\cite{dbscan}     & LiDAR       & 2.3  & 0.3  & 0.5  & 0.0  & 0.3  & 0.0 \\
MODEST$^{\dagger}$~\cite{modest}     & LiDAR       & 18.5 & 6.5  & 11.8 & 0.2  & 1.5  & 1.1 \\
OYSTER$^{\dagger}$~\cite{oyster}     & LiDAR       & 30.5 & 14.7 & 4.3  & 0.2  & 1.3  & 0.3 \\
CPD~\cite{cpd}                    & LiDAR       & 45.9 & \underline{30.5} & 21.9 & \textbf{14.7} & \textbf{4.3} & \textbf{3.8} \\
OpenBox$^{\ast}$~\cite{lee2025openbox} (orig.) & LiDAR + Cam. & \textbf{61.6} & \textbf{33.7} & \textbf{44.3} & \underline{14.0} & \underline{1.8} & \underline{1.5} \\
\textbf{Ours}$^{\ast}$ (zero-shot, $t{=}0.7$) & LiDAR + Cam. & \underline{56.6} & 26.7 & \underline{25.7} & 11.0 & 1.4 & 0.9 \\
\midrule
\textcolor{gray}{Human annotation} & \textcolor{gray}{--} & \textcolor{gray}{93.3} & \textcolor{gray}{75.7} & \textcolor{gray}{87.3} & \textcolor{gray}{77.9} & \textcolor{gray}{58.8} & \textcolor{gray}{54.9} \\
\bottomrule
\end{tabular}}
\end{table}

\paragraph{ScanNet20.}
We report AP$_{25}$ on the 14 categories shared by ScanNet20~\cite{ov3det} and ScanNet18~\cite{votenet}.
Since indoor objects are static, scanned as a dense mesh, and seen from many views, box fitting and trajectory refinement are replaced by the multi-view instance aggregation of Zoo3D~\cite{lemeshko2025zoo3d}: of the 300 sharpest frames of a scan, the pseudo-label masks of 45 frames are lifted onto the mesh and merged into instances by the mask graph of Zoo3D.
Each instance is cleaned by DBSCAN and by a majority vote over the frames that observe each vertex, and its axis-aligned box is grown over every ScanNet mesh segment of which at least 25\% of the vertices belong to it; the ground truth was annotated on these segments.
A box is scored by its vote confidence times $\min(1, F/5)$ for $F$ observing frames, and overlapping boxes of the same category are merged.
The 2D stage has no closed-set detector, and the prompt shows the candidate label as a hint that may be wrong.

\paragraph{UAV dataset.}
The UAV dataset contains 158 scenes recorded in CARLA-Air~\cite{carlaair} by a drone that flies 50\,m above a vehicle, with two LiDARs (about 216{,}000 points per frame) and a camera at a pitch of $-45^\circ$ ($1920 \times 1080$ pixels, $90^\circ$ horizontal field of view).
We evaluate on the 1{,}060 keyframes of its 24 validation scenes (3{,}873 frames, 76{,}839 annotated 3D boxes).
Boxes are expressed in a leveled frame below the drone, a track that moves less than 1\,m receives a single box, and the orientation prior is not used.

\paragraph{Image-only setting.}
On nuScenes, DVGT reconstructs a point map from the 6 cameras at $512 \times 288$ pixels with a temporal context of 4 frames at 2\,Hz; the 25\% least confident points and points beyond 80\,m are dropped, and the metric scale is used without alignment.
On ScanNet, the point cloud is reconstructed by DUSt3R~\cite{dust3r}.

\section{Additional Quantitative Results}
\label{sec:supp_quant}

\begin{table*}[t]
\centering
\caption{Pseudo-label quality on the nuScenes validation split (AP$_{3D}$, \%, center-distance matching). Full version of \cref{tab:pseudo_label_quality} with the fine-tuned and camera-only settings. Baselines: our reproductions. ZS:
zero-shot, \ie, no human labels of the target dataset are used. orig.: original Grounding DINO (GDINO) weights; ft.:
fine-tuned on human-annotated 2D labels (GDINO for OpenBox and AutoExpert, YOLO for ours). \#Cls is the number of
categories a method annotates; mAP$_{3D}$ is averaged over all 14 categories, and a category that is not annotated
(``--'') counts as 0. mAP$_{3D}$ and NDS are given in two score settings. Raw score: every label keeps its own score
and no label is removed. Thresholded: the labels with a score below a threshold $t$ are removed and the scores of
the kept labels are set to 1; $t$ maximizes the mAP$_{3D}$ of each method, giving $t=0.20$ and $0.30$ for AutoExpert (orig., ft.), $0.50$ and $0.55$ for ours
(zero-shot, ft.), and $0.50$ for ours (camera only). OpenBox labels have no score, so both settings give the same result. The per-category
AP$_{3D}$ uses the raw score. Bold: best; underline: second best within each group and setting.}
\label{tab:supp_nusc_labels}
\setlength{\tabcolsep}{3pt}
\iflatexml\scriptsize\fi
\resizebox{\linewidth}{!}{%
\begin{tabular}{lcccccccccccccccccccc}
\toprule
\multirow{2}{*}{Method} & \multirow{2}{*}{ZS} & \multirow{2}{*}{\#Cls} & \multicolumn{2}{c}{Raw score} & \multicolumn{2}{c}{Thresholded} & \multicolumn{5}{c}{Vehicles} & \multicolumn{5}{c}{Persons} & \multicolumn{2}{c}{Two-wheelers} & \multicolumn{2}{c}{Static objects} \\
\cmidrule(lr){4-5}\cmidrule(lr){6-7}\cmidrule(lr){8-12}\cmidrule(lr){13-17}\cmidrule(lr){18-19}\cmidrule(lr){20-21}
 & & & mAP$_{3D}$ & NDS & mAP$_{3D}$ & NDS & Car & Truck & Bus & Trailer & C.V. & Stroller & Adult & Child & Police & C.W. & Moto. & Bicycle & Cone & Barrier \\
\midrule
\multicolumn{21}{l}{\textit{Zero-shot}} \\
OpenBox~\cite{lee2025openbox} (orig.) & \ding{51} & 14 & 6.0 & 15.2 & 6.0 & 15.2 & 18.6 & 6.7 & 17.3 & 0.0 & 2.0 & 0.0 & 11.6 & 0.3 & \underline{1.0} & 3.3 & 6.8 & 4.4 & 11.7 & 0.3 \\
AutoExpert~\cite{ma2025annoguide} (orig.) & \ding{51} & 14 & \textbf{19.9} & \underline{24.1} & \underline{11.4} & \underline{18.3} & \underline{42.9} & \textbf{21.2} & \underline{23.7} & \underline{0.1} & \textbf{11.0} & \textbf{4.1} & \textbf{53.3} & \textbf{3.2} & 0.6 & \underline{4.6} & \textbf{38.3} & \underline{20.6} & \textbf{51.4} & \underline{3.3} \\
\textbf{Ours} & \ding{51} & 14 & \underline{19.5} & \textbf{25.5} & \textbf{15.1} & \textbf{22.2} & \textbf{44.3} & \underline{18.2} & \textbf{30.3} & \textbf{1.8} & \underline{10.1} & \underline{2.5} & \underline{35.1} & \underline{2.0} & \textbf{20.5} & \textbf{16.2} & \underline{28.9} & \textbf{23.0} & \underline{30.0} & \textbf{9.8} \\
\midrule
\multicolumn{21}{l}{\textit{2D detector fine-tuned on human labels}} \\
OpenBox~\cite{lee2025openbox} (ft.) & \ding{55} & 10 & 10.5 & 15.6 & 10.5 & 15.6 & 26.1 & 16.1 & 24.8 & \textbf{5.7} & \underline{10.2} & -- & 16.5 & -- & -- & -- & 22.3 & 7.9 & 11.4 & 5.3 \\
AutoExpert~\cite{ma2025annoguide} (ft.) & \ding{55} & 14 & \textbf{30.1} & \textbf{31.0} & \textbf{18.9} & \textbf{24.0} & \underline{45.9} & \textbf{24.1} & \underline{31.5} & \underline{2.1} & \textbf{16.2} & \textbf{44.5} & \textbf{63.4} & \textbf{5.4} & \underline{3.6} & \textbf{31.4} & \textbf{51.1} & \underline{28.2} & \textbf{57.6} & \underline{16.8} \\
\textbf{Ours} (ft.\ YOLO) & \ding{55} & 14 & \underline{24.6} & \underline{28.7} & \underline{17.8} & \underline{23.9} & \textbf{46.9} & \underline{20.3} & \textbf{35.5} & 1.8 & \underline{10.2} & \underline{2.4} & \underline{45.4} & \underline{2.2} & \textbf{24.5} & \underline{17.1} & \underline{38.1} & \textbf{29.4} & \underline{35.0} & \textbf{35.0} \\
\midrule
\multicolumn{21}{l}{\textit{Camera only (point cloud reconstructed by DVGT-1)}} \\
\textbf{Ours} & \ding{51} & 14 & 13.6 & 16.2 & 8.7 & 12.8 & 29.1 & 11.3 & 18.4 & 1.4 & 4.6 & 1.9 & 19.2 & 0.7 & 15.4 & 6.7 & 17.5 & 16.6 & 24.9 & 23.2 \\
\bottomrule
\end{tabular}}
\end{table*}

\paragraph{Fine-tuned 2D detector.}
In the optional fine-tuned setting (\cref{sec:supp_adapt}), the closed-set 2D detector is trained on human-annotated 2D boxes of the base categories: 9 of the 14 categories on nuScenes, projected from the ground-truth 3D boxes, and all three categories on WOD.
\cref{tab:supp_nusc_labels} extends \cref{tab:pseudo_label_quality} with this setting on nuScenes and repeats the camera-only row for comparison.
Our method reaches 17.8 mAP$_{3D}$ with thresholded scores, 7.3 points higher than OpenBox and 1.1 points lower than AutoExpert (24.6 \vs 30.1 with raw scores); more than half of this gap comes from \textit{stroller} (2.4 \vs 44.5).
The novel categories \textit{trailer}, \textit{stroller}, and \textit{child} remain difficult for our method, with AP$_{3D}$ of at most 2.4, because they are rare and receive no 2D labels.
On WOD (\cref{tab:supp_wod_labels}), for objects in the camera frustum, our labels reach 32.3 and 7.6 AP$_{3D}$ for \textit{vehicle} at IoU 0.5 and 0.7, compared with 22.2 and 4.7 for OpenBox (ft.) and 13.9 and 6.0 for CPD, and 15.3 AP$_{3D}$ for \textit{cyclist} at IoU 0.3, compared with 5.4 for OpenBox.
For \textit{pedestrian}, they are on par with OpenBox at IoU 0.3 (24.6 \vs 25.6) but below OpenBox and CPD at IoU 0.5 (3.2 \vs 4.6 and 3.8).
For all objects (360$^\circ$), with CPD boxes outside the camera views, our labels with the fine-tuned detector remain the best for every category at the lower IoU threshold.

\paragraph{Class-agnostic evaluation.}
Methods with few categories are disadvantaged by the per-category evaluation, so \cref{tab:supp_agnostic} treats all 14 nuScenes categories as one class.
Our camera-only pseudo-labels (24.8 AP) also exceed every baseline except AutoExpert.

\begin{table}[!tb]
\centering
\caption{Class-agnostic evaluation on the nuScenes validation split: all 14 categories are treated as one class (AP and NDS in \%; mATE in m, mAOE in rad). All baselines are our reproductions. \textbf{Bold}: best.}
\label{tab:agnostic}
\label{tab:supp_agnostic}
\footnotesize
\setlength{\tabcolsep}{3pt}
\begin{tabular}{l l cc ccc}
\toprule
Method & Modality & AP & NDS & mATE & mASE & mAOE \\
\midrule
MODEST~\cite{modest}               & LiDAR        & 2.8  & 8.4  & 0.805 & 0.658 & 1.592 \\
CPD~\cite{cpd}                     & LiDAR        & 9.0  & 19.6 & 0.594 & 0.414 & 0.879 \\
UNION~\cite{lentsch2025union}      & LiDAR + Cam. & 18.2 & 21.0 & 0.652 & 0.582 & 1.241 \\
OpenBox~\cite{lee2025openbox}      & LiDAR + Cam. & 19.3 & 26.8 & 0.505 & \textbf{0.310} & 1.398 \\
AutoExpert~\cite{ma2025annoguide}  & LiDAR + Cam. & \textbf{44.1} & 42.4 & 0.618 & 0.384 & 0.810 \\
\textbf{Ours}                      & LiDAR + Cam. & 42.5 & \textbf{45.8} & \textbf{0.420} & 0.324 & \textbf{0.715} \\
Ours, camera only                  & Cam.         & 24.8 & 28.8 & 0.854 & 0.357 & 0.722 \\
\bottomrule
\end{tabular}
\end{table}

\paragraph{Waymo.}
\cref{tab:supp_wod_labels} extends \cref{tab:wod_labels} to both score settings and the fine-tuned setting, and \cref{tab:wod} gives the results of Voxel R-CNN trained on the pseudo-labels of each method.

\section{Additional Ablation Studies}
\label{sec:supp_ablation}

\begin{table}[!tb]
\centering
\caption{VLMs as detectors and as verifiers on nuScenes subsets. (a) Direct grounding: the VLM predicts boxes from the category names. (b) Verification: the VLM classifies a marked crop; runtime is per crop.}
\label{tab:vlm_comparison}
\footnotesize
\setlength{\tabcolsep}{4pt}
\begin{tabular}{l ccccc}
\toprule
\multicolumn{6}{l}{\textit{(a) Direct grounding}} \\
Model & P & R & F1 & mAP$_{50:95}$ & AP$_{50}$ \\
\midrule
Grounding DINO & 33.3 & \textbf{20.5} & 25.4 & \textbf{5.8} & \textbf{13.6} \\
Qwen3-VL-4B    & \textbf{69.5} & 12.4 & 21.1 & 2.6 & 7.7 \\
Qwen3-VL-8B    & 50.7 & 18.3 & \textbf{26.9} & 3.6 & 11.1 \\
Qwen3-VL-32B   & 16.6 & 9.5  & 12.1 & 1.1 & 3.6 \\
\bottomrule
\end{tabular}

\vspace{2mm}

\begin{tabular}{l cc}
\toprule
\multicolumn{3}{l}{\textit{(b) Crop verification}} \\
Model & Accuracy (\%) & Runtime (s) \\
\midrule
Qwen3-VL-8B  & 43.8 & \textbf{0.78} \\
Qwen3-VL-32B & \textbf{46.7} & 1.82 \\
\bottomrule
\end{tabular}
\end{table}

\begin{table}[!tb]
\centering
\caption{Effect of the verification prompt on nuScenes. Label: the detector label is given to the VLM; Rules: decision rules for hard cases; Few-shot: examples of hard cases. 3D precision (P), recall (R), and F1 use center-distance matching at 1\,m. No pair of rows differs only in Label, so the table does not isolate the effect of hiding the label.}
\label{tab:vlm_prompt_design}
\small
\setlength{\tabcolsep}{4pt}
\begin{tabular}{ccc c ccc}
\toprule
Label & Rules & Few-shot & 2D AP$_{50}$ & 3D P & 3D R & 3D F1 \\
\midrule
\ding{51} &           &           & 16.1 & 45.0 & 23.5 & 30.8 \\
\ding{51} &           & \ding{51} & 17.4 & 45.0 & 22.9 & 30.4 \\
          & \ding{51} &           & 17.3 & 45.2 & 23.4 & 30.8 \\
          & \ding{51} & \ding{51} & \textbf{18.2} & \textbf{47.7} & \textbf{23.6} & \textbf{31.6} \\
\bottomrule
\end{tabular}
\end{table}

\begin{figure}[t]
\centering
\begin{minipage}{0.98\linewidth}
\scriptsize
\begin{verbatim}
You will receive {num_images} cropped driving-scene
images in order. The PRIMARY object to classify is
marked by a RED box.
Valid nuScenes target labels (use these exact
snake_case spellings):
car, truck, trailer, bus, construction_vehicle,
bicycle, motorcycle, emergency_vehicle, adult, child,
police_officer, construction_worker, stroller,
personal_mobility, pushable_pullable, debris,
traffic_cone, barrier
For each image:
1. Identify only the primary object at the box center
  (or the largest visible object when the center is
  ambiguous).
2. If it is one of the 18 target classes, set keep=true
  and return the exact canonical target label.
3. If it is clearly outside the target taxonomy, set
  keep=false and describe the actual object with a
  short non-target label.
Return ONLY valid JSON:
{"items":[{"index":0,"keep":true,
  "suggested_label":"car"}]}
Canonicalization rules:
- sedan/suv/van/pickup -> car
- rigid/bendy bus -> bus
- ambulance/police car -> emergency_vehicle
- cyclist/bicyclist/bike rider -> bicycle
- motorcyclist/motorbike/scooter rider -> motorcycle
- pedestrian/person -> adult unless child or
  occupational cues are clear
- wheelchair or mobility scooter -> personal_mobility
- dolly/hand cart/shopping cart/wheelbarrow/movable
  garbage bin -> pushable_pullable
- loose road material, dropped objects, or scattered
  fragments -> debris
- traffic cone -> traffic_cone
- construction vehicle -> construction_vehicle
Hard constraints:
- emergency_vehicle, personal_mobility,
  pushable_pullable, debris, traffic_cone, and barrier
  are TARGET classes. Never delete them merely because
  older taxonomies treated them as non-target.
- construction_worker and police_officer require clear
  role cues; otherwise use adult.
- child requires clear child body proportions;
  otherwise use adult.
- stroller means the stroller object is primary, not
  merely an adult standing near one.
- Use unknown only when the object could plausibly be a
  target but its class is genuinely indeterminate.
- Preserve item order. No Markdown and no extra prose.
\end{verbatim}
\end{minipage}
\caption{Verification prompt on nuScenes. Each prompt holds one crop, so \texttt{\{num\_images\}} is 1. The canonicalization rules and the hard constraints are the decision rules of \cref{fig:vlm}. A system message asks the VLM to output only valid JSON. The other datasets use their own prompts.}
\label{fig:supp_prompt}
\end{figure}

\paragraph{VLM as detector or verifier.}
Used directly as a detector, Qwen3-VL attains a lower AP$_{50}$ than Grounding DINO at every model size (at most 11.1 \vs 13.6, \cref{tab:vlm_comparison}), so the VLM is better suited to judge given candidates than to find objects.
For verification, the 32B model is 2.9 points more accurate than the 8B model but more than twice as slow, so we use the 8B model.

\paragraph{Verification prompt.}
In \cref{tab:vlm_prompt_design}, hiding the detector label together with adding decision rules improves the 2D AP$_{50}$ from 16.1 to 17.3 at the same 3D F1, but the two effects are not separated; few-shot examples help most together with rules.

\section{Qualitative Results}
\label{sec:supp_qual}

\begin{figure}[!tb]
\centering
\iflatexml
\includegraphics[width=0.6\linewidth]{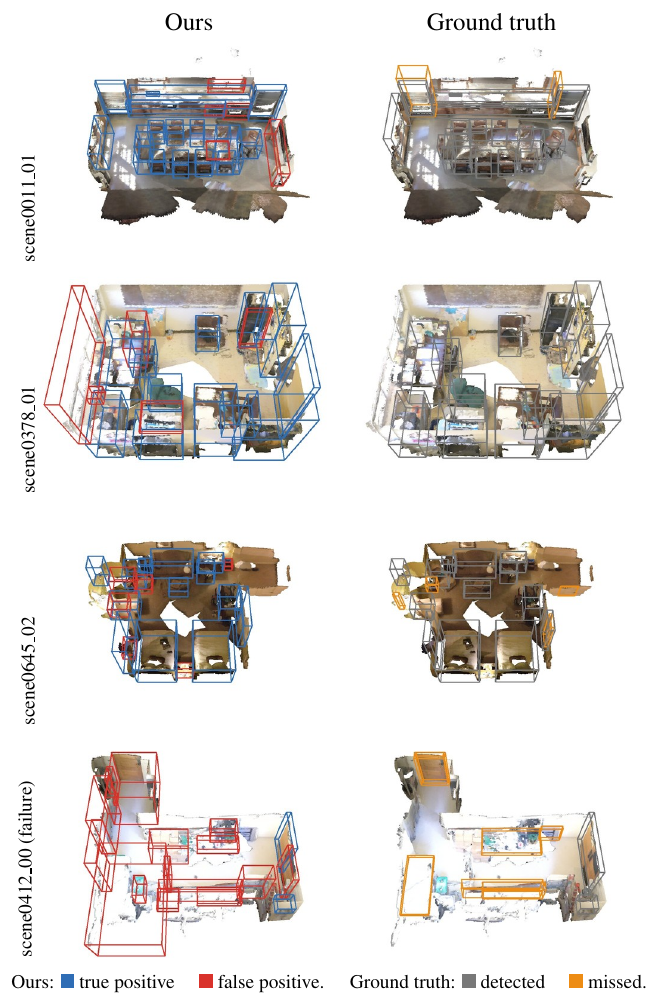}
\else
\setlength{\tabcolsep}{1pt}
\renewcommand{\arraystretch}{0.6}
\begin{tabular}{rcc}
 & \small Ours & \small Ground truth \\
\rotatebox{90}{\scriptsize scene0011\_01} & \includegraphics[width=0.44\linewidth]{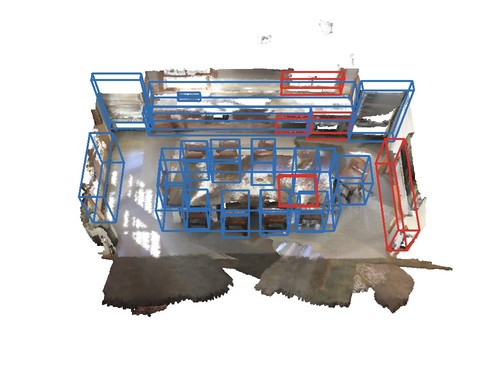} & \includegraphics[width=0.44\linewidth]{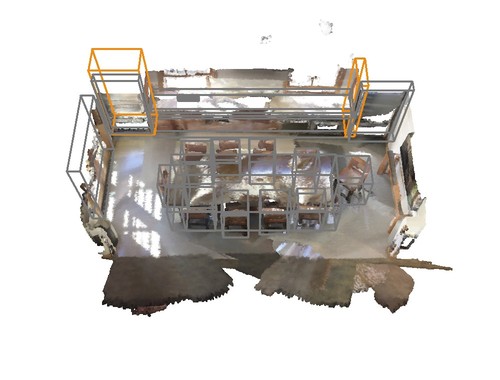} \\
\rotatebox{90}{\scriptsize scene0378\_01} & \includegraphics[width=0.44\linewidth]{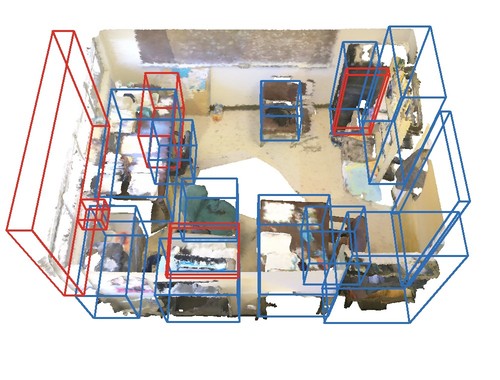} & \includegraphics[width=0.44\linewidth]{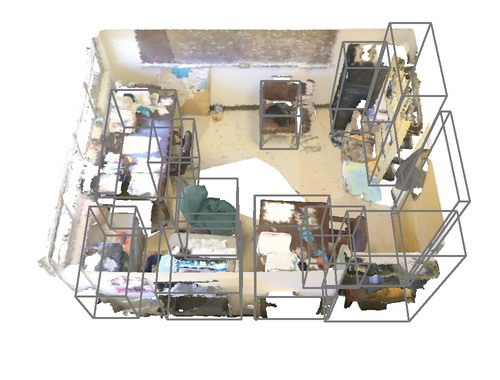} \\
\rotatebox{90}{\scriptsize scene0645\_02} & \includegraphics[width=0.44\linewidth]{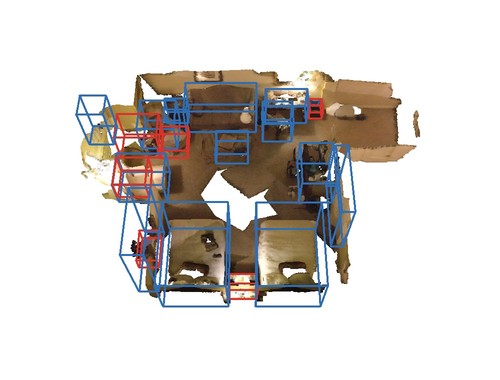} & \includegraphics[width=0.44\linewidth]{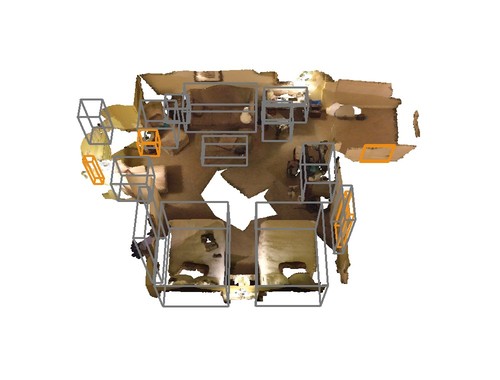} \\
\rotatebox{90}{\scriptsize scene0412\_00 (failure)} & \includegraphics[width=0.44\linewidth]{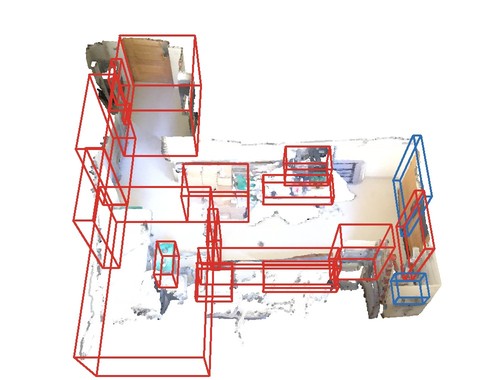} & \includegraphics[width=0.44\linewidth]{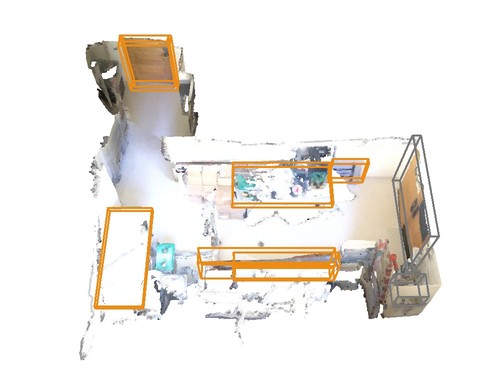} \\
\end{tabular}
\\[3pt]{\scriptsize Ours: \qbox{qcar}~true positive \quad \qbox{qfp}~false positive. \quad
Ground truth: \qbox{qhit}~detected \quad \qbox{qmiss}~missed.}
\fi
\caption{Our 3D boxes (left) and the ground truth (right) on four ScanNet20 validation scenes, shown on the reconstructed mesh with the walls cut at 1.5\,m. A box is a true positive if it overlaps a ground-truth box of the same category with 3D IoU $\geq 0.25$, on the 14 categories of \cref{tab:scannet_comparison} and without box merging. The first three scenes are typical results; in the failure case at the bottom, most of our boxes are false positives.}
\label{fig:qual_scannet}
\end{figure}

All pseudo-labels are shown without a score threshold, and colors denote category groups; UNION predicts class-agnostic objects, and CPD only \textit{vehicle}, \textit{pedestrian}, and \textit{cyclist}.

\begin{figure*}[t]
\centering
\iflatexml
\includegraphics[width=\linewidth]{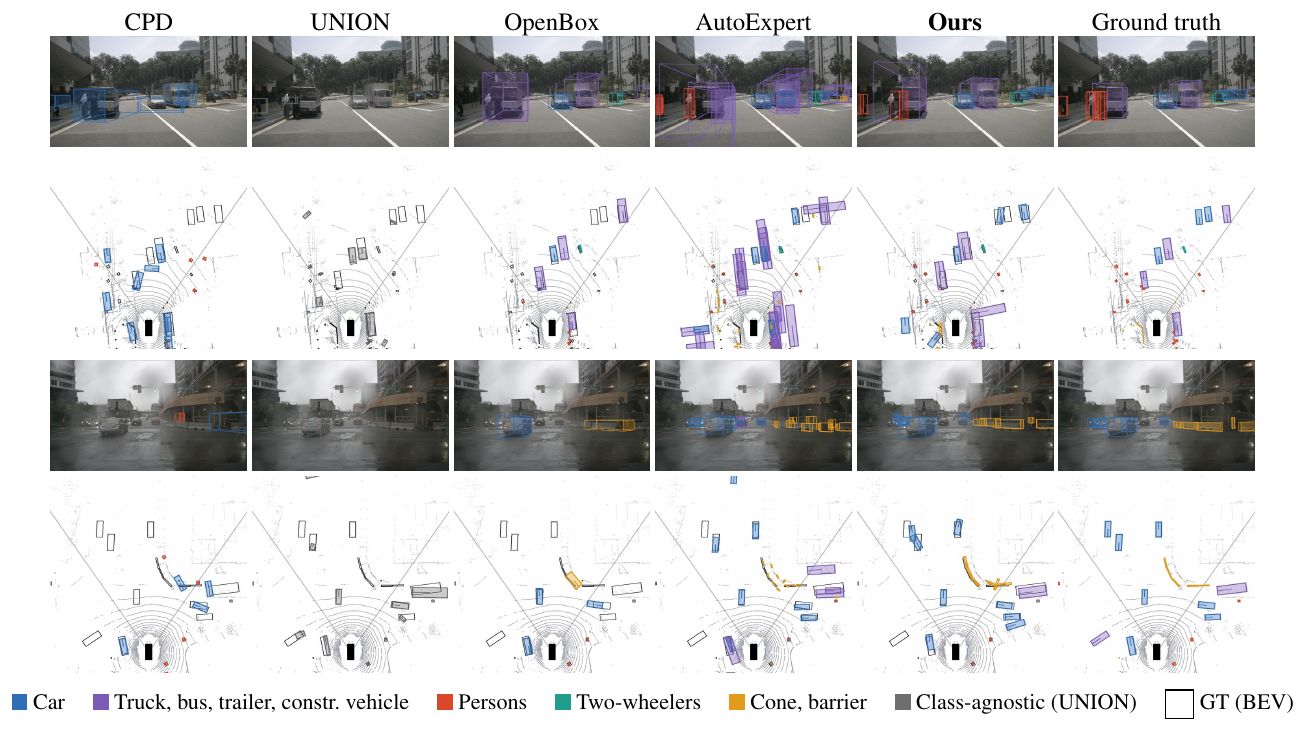}
\else
\setlength{\tabcolsep}{1pt}
\renewcommand{\arraystretch}{0.6}
\begin{tabular}{cccccc}
\small CPD & \small UNION & \small OpenBox & \small AutoExpert & \small \textbf{Ours} & \small Ground truth \\
\includegraphics[width=0.14\textwidth]{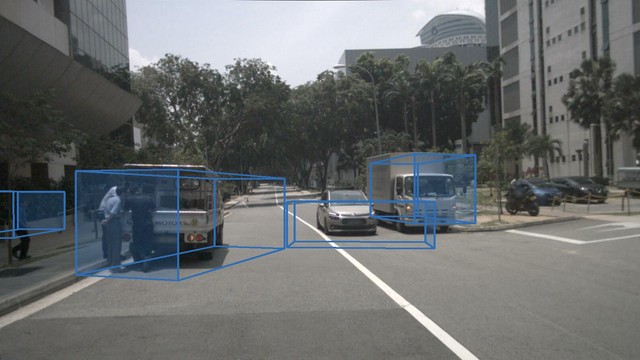} & \includegraphics[width=0.14\textwidth]{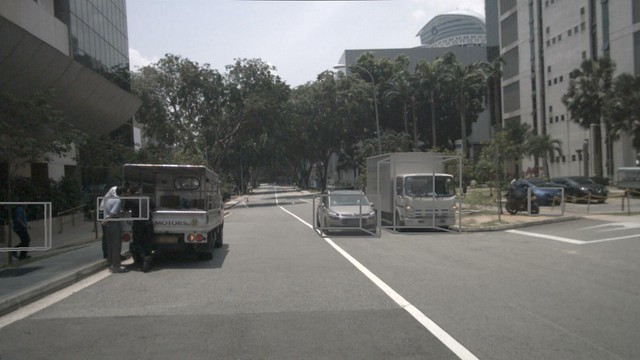} & \includegraphics[width=0.14\textwidth]{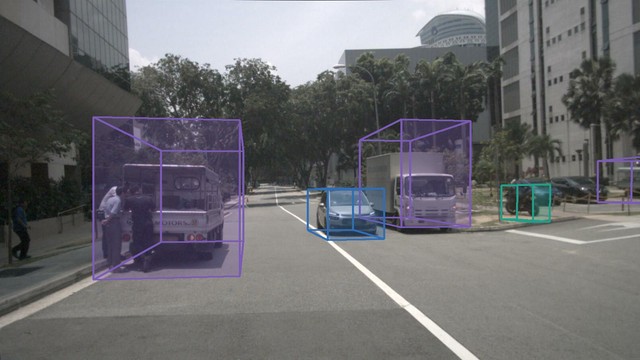} & \includegraphics[width=0.14\textwidth]{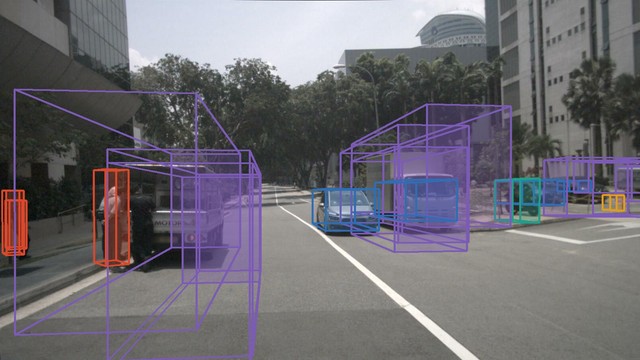} & \includegraphics[width=0.14\textwidth]{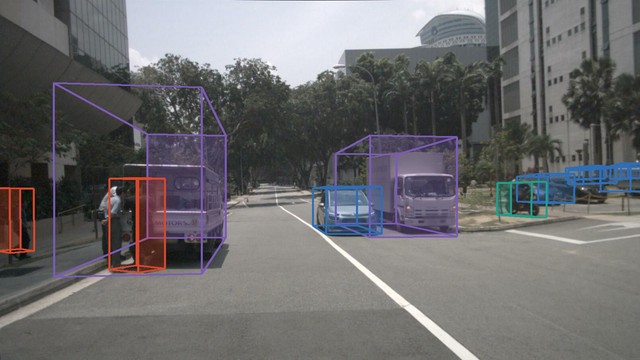} & \includegraphics[width=0.14\textwidth]{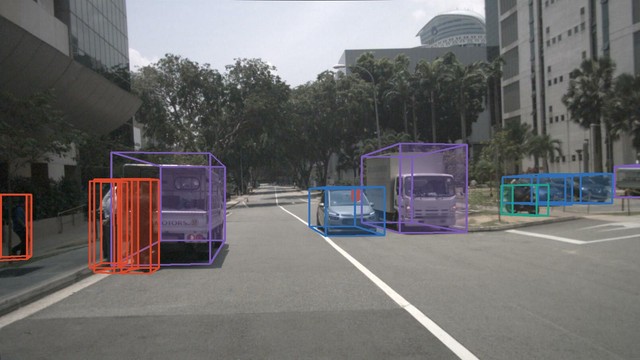} \\
\includegraphics[width=0.14\textwidth]{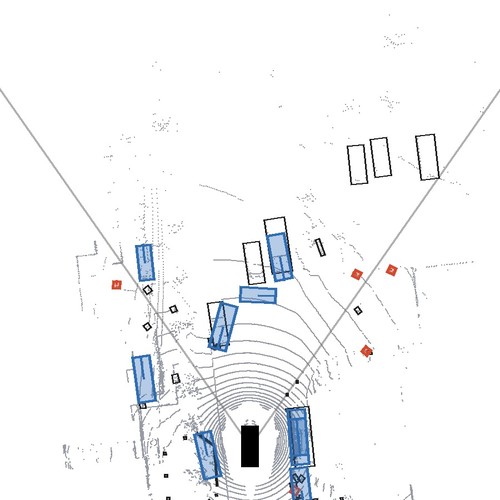} & \includegraphics[width=0.14\textwidth]{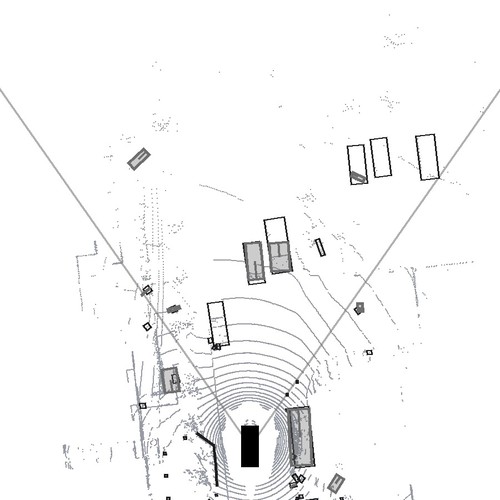} & \includegraphics[width=0.14\textwidth]{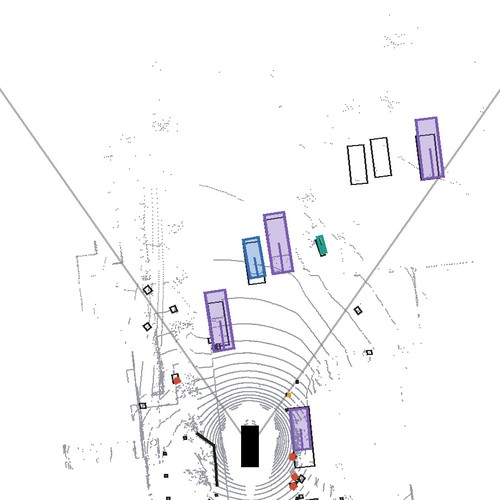} & \includegraphics[width=0.14\textwidth]{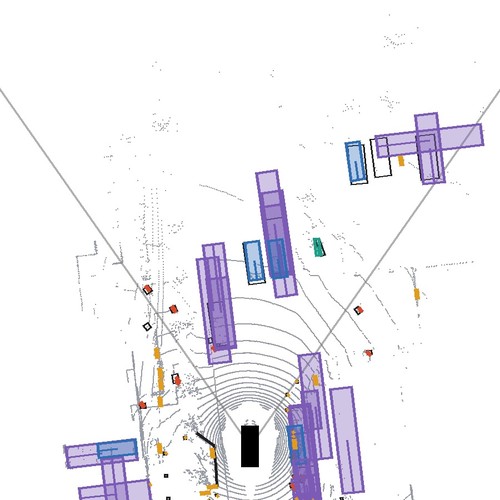} & \includegraphics[width=0.14\textwidth]{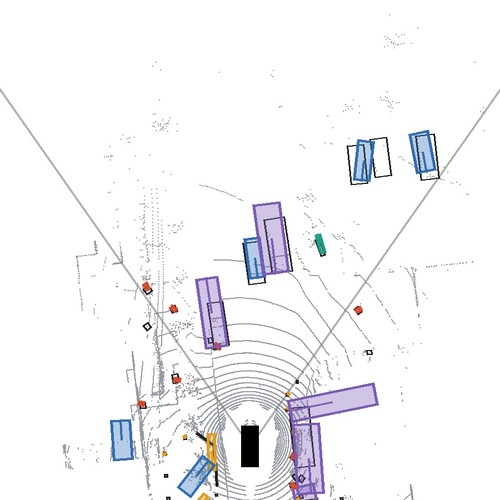} & \includegraphics[width=0.14\textwidth]{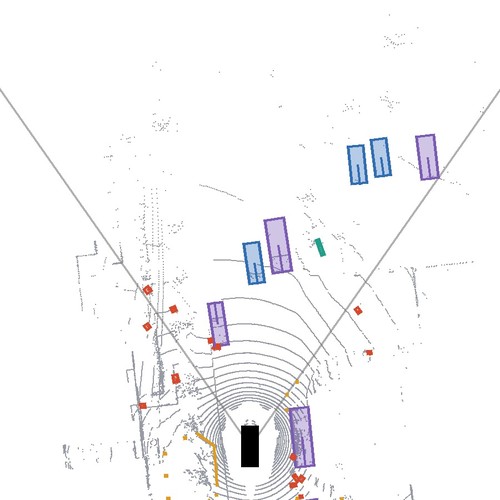} \\[2pt]
\includegraphics[width=0.14\textwidth]{imgs/supp_fig/src/nusc_scene-0904_cpd_cam.jpg} & \includegraphics[width=0.14\textwidth]{imgs/supp_fig/src/nusc_scene-0904_union_cam.jpg} & \includegraphics[width=0.14\textwidth]{imgs/supp_fig/src/nusc_scene-0904_openbox_cam.jpg} & \includegraphics[width=0.14\textwidth]{imgs/supp_fig/src/nusc_scene-0904_autoexpert_cam.jpg} & \includegraphics[width=0.14\textwidth]{imgs/supp_fig/src/nusc_scene-0904_ours_cam.jpg} & \includegraphics[width=0.14\textwidth]{imgs/supp_fig/src/nusc_scene-0904_gt_cam.jpg} \\
\includegraphics[width=0.14\textwidth]{imgs/supp_fig/src/nusc_scene-0904_cpd_bev.jpg} & \includegraphics[width=0.14\textwidth]{imgs/supp_fig/src/nusc_scene-0904_union_bev.jpg} & \includegraphics[width=0.14\textwidth]{imgs/supp_fig/src/nusc_scene-0904_openbox_bev.jpg} & \includegraphics[width=0.14\textwidth]{imgs/supp_fig/src/nusc_scene-0904_autoexpert_bev.jpg} & \includegraphics[width=0.14\textwidth]{imgs/supp_fig/src/nusc_scene-0904_ours_bev.jpg} & \includegraphics[width=0.14\textwidth]{imgs/supp_fig/src/nusc_scene-0904_gt_bev.jpg} \\
\end{tabular}
\\[3pt]\qlegend
\fi
\caption{Full version of \cref{fig:qual_nuscenes}: pseudo-labels of all methods on the same two keyframes of the nuScenes validation split, scene-0966 (top, a street with a truck, pedestrians, and a motorcycle) and scene-0904 (bottom, rain, with barriers along a construction site). For each keyframe, the first row shows the boxes projected into CAM\_FRONT, and the second row shows a bird's-eye view of the LiDAR sweep (ego vehicle at the bottom, forward up, gray lines: field of view of CAM\_FRONT), with the ground truth as black outlines.}
\label{fig:supp_qual_nuscenes}
\end{figure*}

\begin{figure*}[t]
\centering
\iflatexml
\includegraphics[width=\linewidth]{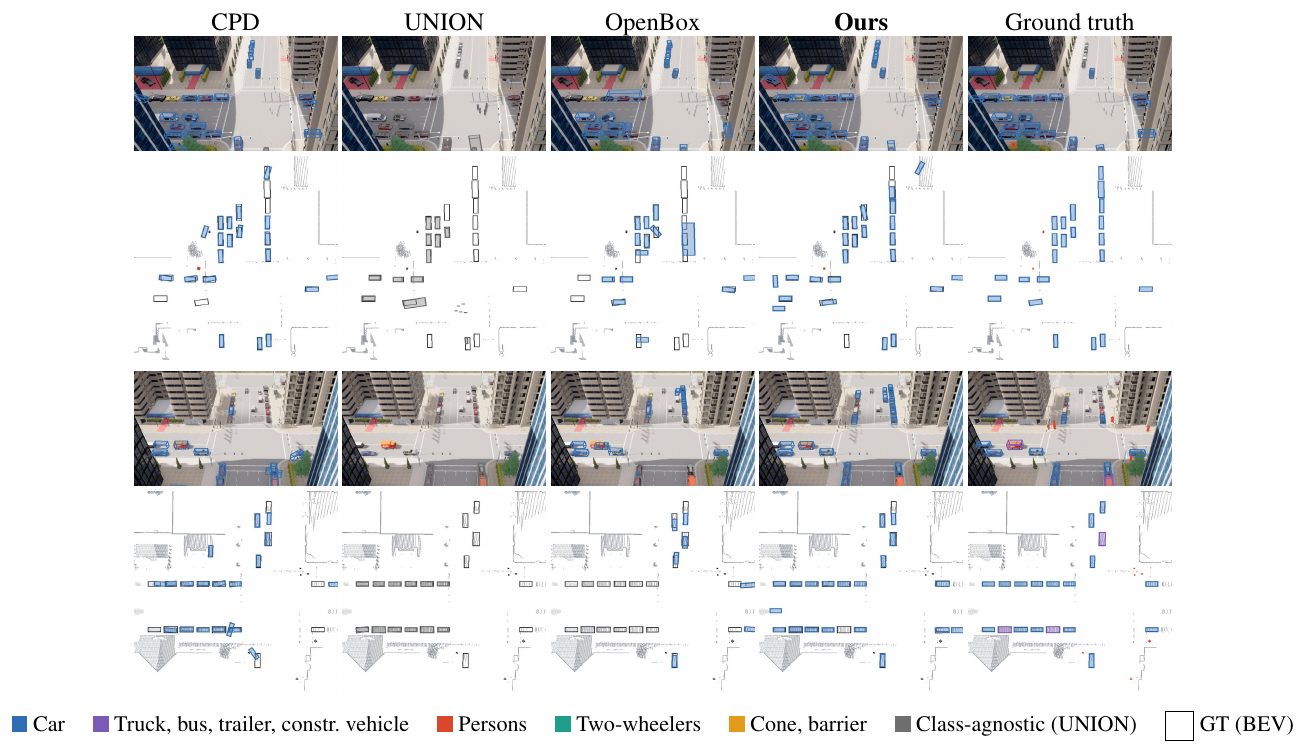}
\else
\setlength{\tabcolsep}{1pt}
\renewcommand{\arraystretch}{0.6}
\begin{tabular}{ccccc}
\small CPD & \small UNION & \small OpenBox & \small \textbf{Ours} & \small Ground truth \\
\includegraphics[width=0.145\textwidth]{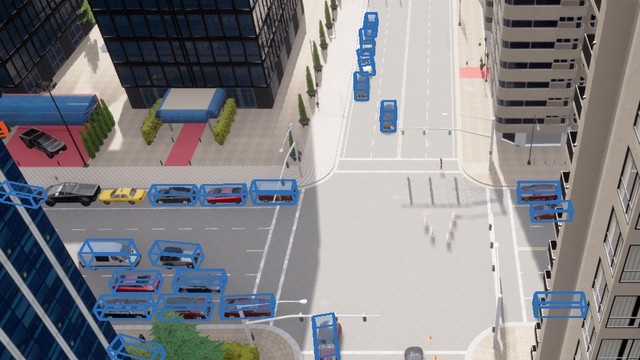} & \includegraphics[width=0.145\textwidth]{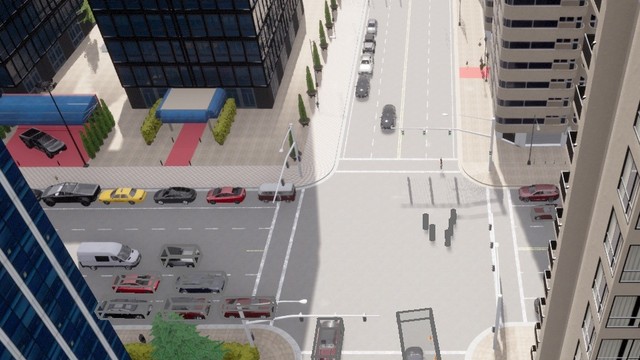} & \includegraphics[width=0.145\textwidth]{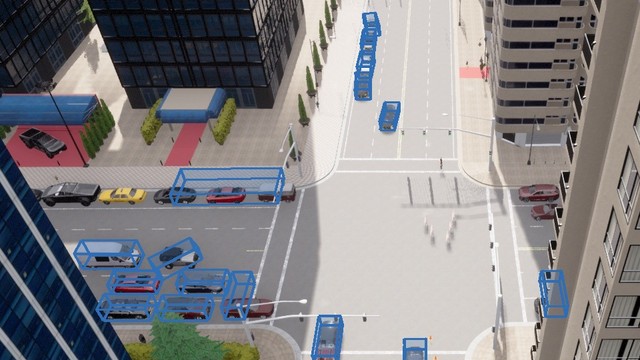} & \includegraphics[width=0.145\textwidth]{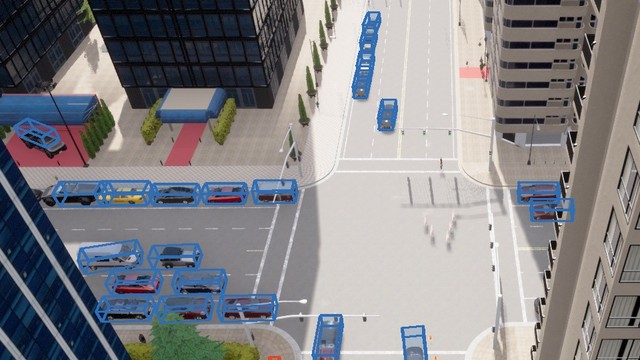} & \includegraphics[width=0.145\textwidth]{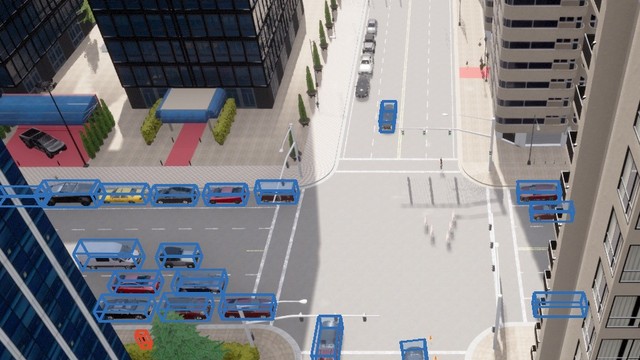} \\
\includegraphics[width=0.145\textwidth]{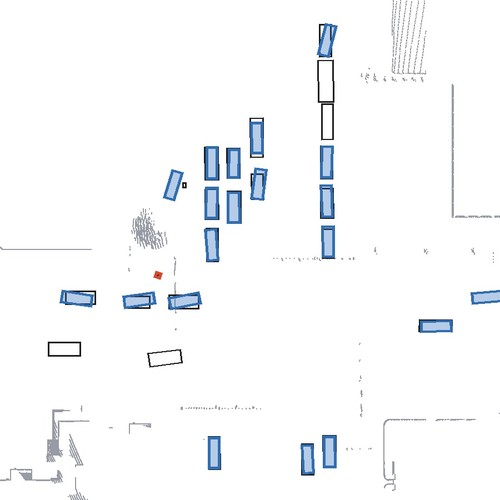} & \includegraphics[width=0.145\textwidth]{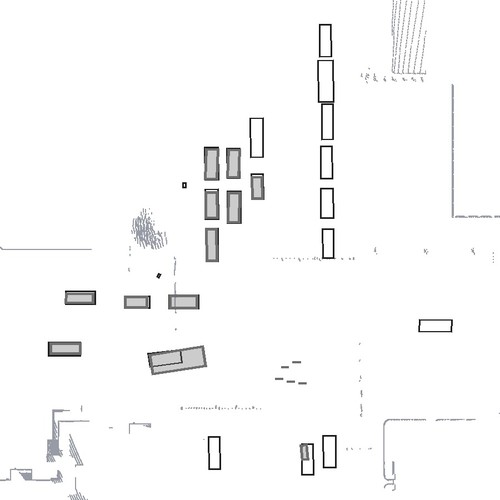} & \includegraphics[width=0.145\textwidth]{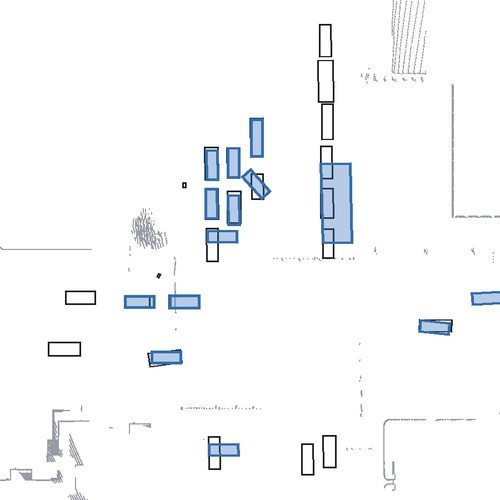} & \includegraphics[width=0.145\textwidth]{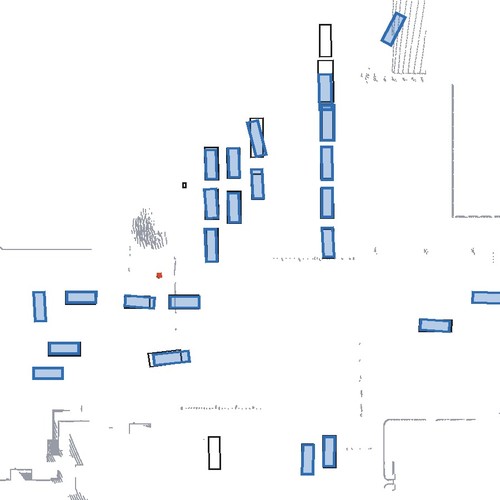} & \includegraphics[width=0.145\textwidth]{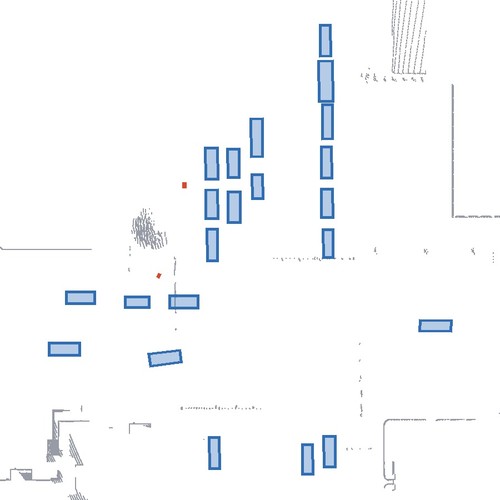} \\[2pt]
\includegraphics[width=0.145\textwidth]{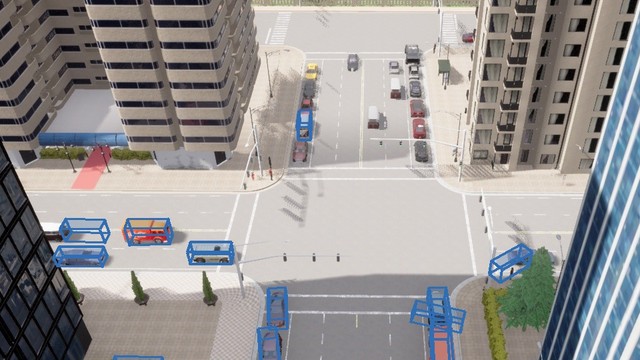} & \includegraphics[width=0.145\textwidth]{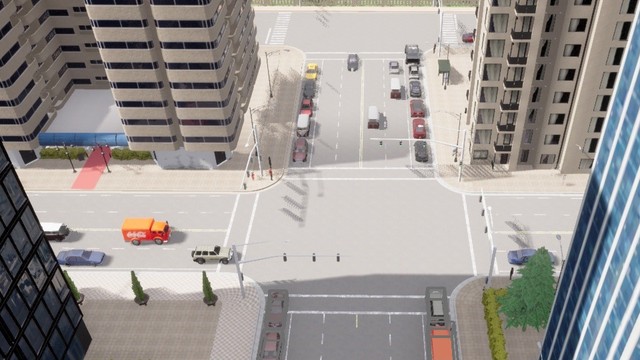} & \includegraphics[width=0.145\textwidth]{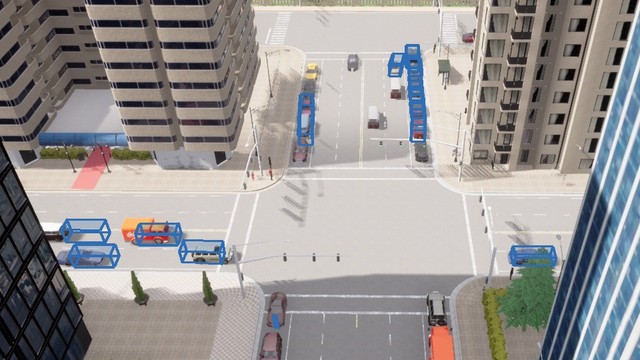} & \includegraphics[width=0.145\textwidth]{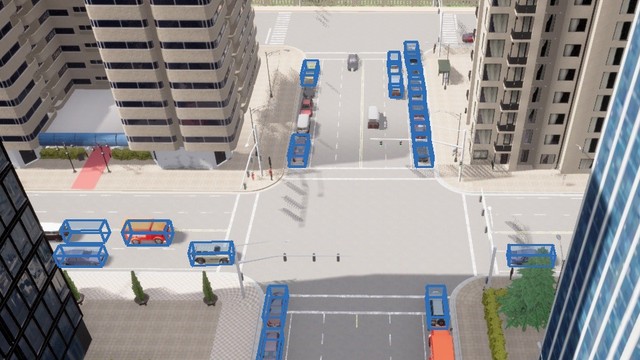} & \includegraphics[width=0.145\textwidth]{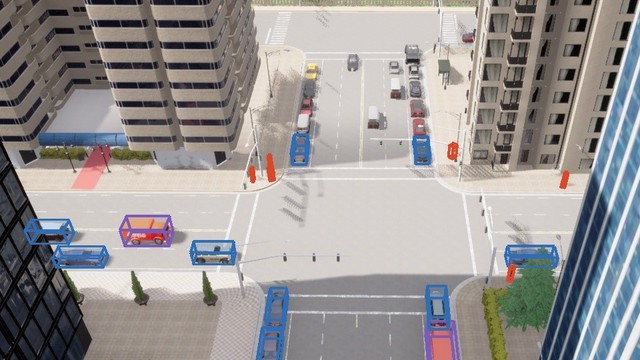} \\
\includegraphics[width=0.145\textwidth]{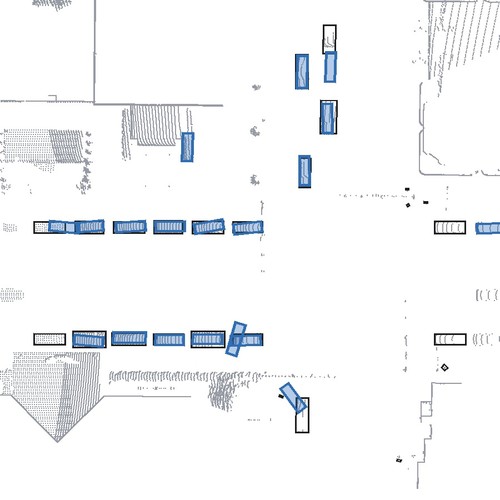} & \includegraphics[width=0.145\textwidth]{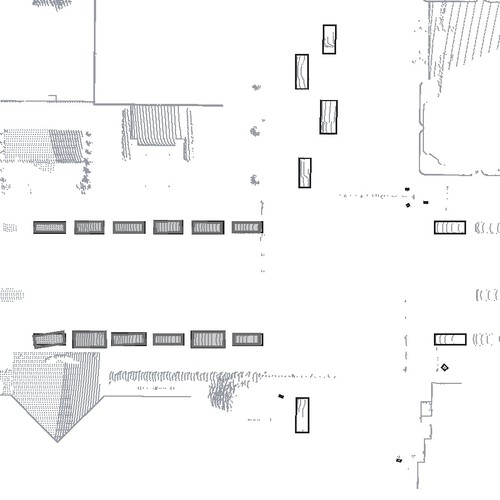} & \includegraphics[width=0.145\textwidth]{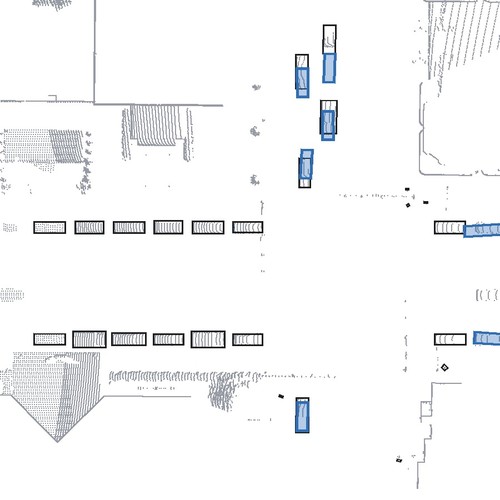} & \includegraphics[width=0.145\textwidth]{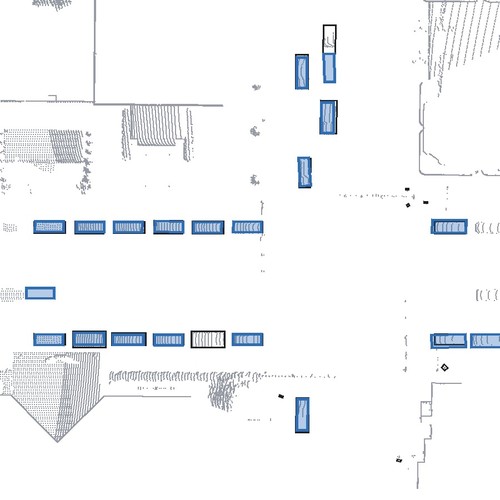} & \includegraphics[width=0.145\textwidth]{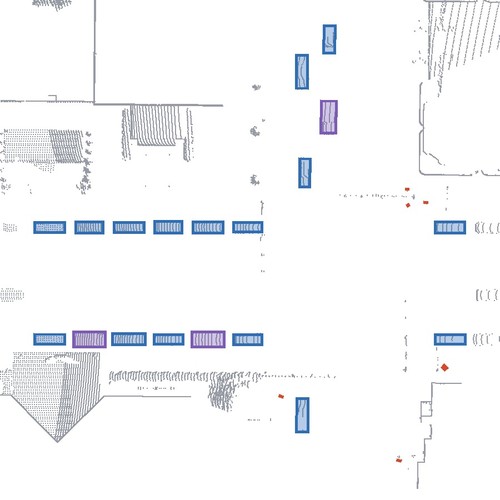} \\
\end{tabular}
\\[3pt]\qlegend
\fi
\caption{Pseudo-labels of all methods on the same two keyframes of our UAV dataset: an intersection in a construction zone (top) and a two-lane street with parked vehicles (bottom). For each keyframe, the first row shows the boxes projected into a crop of the drone image, and the second row shows a bird's-eye view of the LiDAR sweep with the ground truth as black outlines. Only objects whose center projects into the drone image are drawn. The evaluation uses \textit{vehicle} only.}
\label{fig:qual_uav}
\end{figure*}

\paragraph{nuScenes.}
In \cref{fig:supp_qual_nuscenes}, CPD and UNION annotate no cones or barriers, and OpenBox outputs few boxes.
In scene-0966, with 18 persons and 15 cones and barriers, our pseudo-labels match 27 of the 44 ground-truth objects within 2\,m, compared with 10, 13, and 13 for CPD, UNION, and OpenBox; AutoExpert matches 35 but outputs 95 boxes, against 38 for ours.

\paragraph{UAV dataset.}
In \cref{fig:qual_uav}, ours match 21 of 24 and 17 of 25 ground-truth vehicles, CPD 20 and 14, UNION 12 and 12, and OpenBox 13 and 4.

\paragraph{ScanNet20.}
In \cref{fig:qual_scannet}, our method recovers complete boxes for large furniture; over the 312 scenes, 79\% of our false positives overlap no ground-truth box of the 14 categories, 11\% are loose boxes of the right category, and 9\% have the wrong category.

\end{document}